\documentclass[10pt]{article}

\usepackage[letterpaper,margin=0.86in,top=0.86in,bottom=0.95in]{geometry}
\usepackage{amsmath,amssymb}
\usepackage{graphicx}
\usepackage{booktabs}
\usepackage{multirow}
\usepackage{tabularx}
\usepackage{array}
\usepackage{ragged2e}
\usepackage{makecell}
\usepackage{caption}
\usepackage{subcaption}
\usepackage{xcolor}
\usepackage{enumitem}
\usepackage{url}
\usepackage{xurl}
\usepackage{seqsplit}
\usepackage[hidelinks]{hyperref}
\usepackage{placeins}
\graphicspath{{figures/}}
\setlist[itemize]{leftmargin=1.4em,itemsep=1pt,topsep=2pt}
\setlist[enumerate]{leftmargin=1.5em,itemsep=1pt,topsep=2pt}
\newcolumntype{Y}{>{\RaggedRight\arraybackslash}X}
\newcolumntype{L}[1]{>{\RaggedRight\arraybackslash}p{#1}}
\newcommand{\code}[1]{\seqsplit{#1}}
\newcommand{\datasetname}{MARIS-Forecast}
\newcommand{\tracka}{Track~A}
\newcommand{\trackb}{Track~B}
\newcommand{\codeurl}{\url{https://github.com/mark000071/MARIS-Forecast}}
\newcommand{\dataurl}{\url{https://huggingface.co/datasets/mark000071/envship_v2_datasets}}
\newcommand{\zenodourl}{\url{https://zenodo.org/records/22133156}}
\newcommand{\zenododoi}{\path{10.5281/zenodo.22133156}}
\title{\bfseries A multi-region AIS dataset with temporally aligned maritime context for vessel trajectory forecasting}

\author{
\begin{tabular}{c}
Kun Ma$^{1,2,3}$, Qilong Han$^{1}$, Xiao Han$^{2}$, Jingzheng Yao$^{2,*}$, Chengjing Song$^{2}$, \\Tianyu Gao$^{2}$, 
Chunrui Na$^{2,4}$, Ziqi Zhou$^{5}$, Hao Wang$^{1}$, Jiaying Sun$^{2}$, and Changmao Wu$^{6}$\\[4pt]
\footnotesize $^{1}$College of Computer Science and Technology, Harbin Engineering University, Harbin, China\\
\footnotesize $^{2}$Yantai Research Institute, Harbin Engineering University, Yantai, China\\
\footnotesize $^{3}$Department of Electronics and Telecommunications, Politecnico di Torino, Turin, Italy\\
\footnotesize $^{4}$School of Civil and Environmental Engineering, Nanyang Technological University, Singapore\\
\footnotesize $^{5}$School of Electrical Engineering and Computer Science, TU Berlin, Germany\\
\footnotesize $^{6}$Institute of Software, Chinese Academy of Sciences, Beijing, China\\[3pt]
\footnotesize $^{*}$Correspondence: \texttt{yaojingzheng@hrbeu.edu.cn}\\
\end{tabular}
}
\date{}

\begin{document}
\maketitle

\begin{abstract}
\noindent

Automatic Identification System (AIS) archives record maritime traffic at scale, but few are released as forecasting-ready datasets with fixed splits, multiple prediction horizons, sample-aligned context and auditable quality control. We present MARIS-Forecast, a multi-region AIS dataset for context-aware vessel trajectory forecasting, built from four public sources covering Danish, United States, Greek and Norwegian waters. One shared pipeline normalises schemas, filters invalid reports, resamples trajectories to a 20-second grid, splits by vessel and attaches per-sample context. Two tracks pair 10~min of history with a 10~min future, and 30~min with a 60~min future. A stable identifier links each window to its trajectory arrays, environmental rasters and signed-distance fields, shoreline vectors, social neighbours, and anchor-time weather, sea-state, port and traffic fields. The short-term track draws on 9{,}855 vessels and 42{,}536 trajectory segments, the long-horizon track on 4{,}156 vessels and 10{,}500 segments; the cleaned segments and a window-to-segment mapping are also released for assessing sample dependence. An OpenStreetMap temporal-consistency audit flags every window; the recommended view retains 326{,}316 of 330{,}000 short-term and 99{,}191 of 106{,}857 long-horizon samples.
\end{abstract}

\section*{Background \& Summary}

Maritime trajectory forecasting is used in traffic monitoring, collision-risk assessment, route planning, port operations and autonomous-navigation studies~\cite{perera2012maritime,zhang2022beyond}. Automatic Identification System (AIS) transponders broadcast vessel position, speed over ground (SOG), course over ground (COG), heading and navigational status at sub-minute to multi-minute intervals, producing dense mobility traces over coastal, port and ocean-scale waters~\cite{tu2017aissurvey,yang2019bigdata}. These archives have supported maritime analytics tasks including traffic-flow and behaviour modelling~\cite{liang2022finegrained,murray2021regional}, anomaly and route-deviation detection~\cite{pallotta2013tread,nguyen2022geotracknet,ribeiro2023anomaly,wolsing2022anomaly}, vessel-type classification~\cite{huang2024classification}, fishing-activity analysis~\cite{han2025fishing}, estimated-time-of-arrival and destination prediction~\cite{park2021eta,zhang2020destination}, and collision-risk assessment~\cite{gao2024graph}. Because raw AIS streams are noisy, irregularly sampled and affected by coverage gaps, trajectory reconstruction, denoising and quality control remain essential preprocessing steps~\cite{chen2020reconstruction,zhang2018reconstruction,zhang2022denoising}.

Vessel trajectory prediction has progressed from filtering- and physics-based estimators~\cite{perera2012maritime} to data-driven sequence models. Recurrent, convolutional, graph-based and Transformer-based architectures are now widely used for short- and long-horizon vessel trajectory forecasting~\cite{capobianco2021deep,tang2022lstm,you2020stseq2seq,liu2022deeplearning,nguyen2021traisformer,qiang2023mstformer}, as summarised by recent surveys~\cite{zhang2022beyond,li2023review}. In parallel, research on pedestrian and road-vehicle motion forecasting has shown that surrounding agents and scene geometry are critical for socially and physically plausible prediction~\cite{alahi2016social,gupta2018social,salzmann2020trajectron++,mohamed2020socialstgcnn,yuan2021agentformer,zhou2022hivt,ngiam2022scene,shi2022mtr}. This insight is increasingly relevant to maritime forecasting, where vessel interactions, shoreline geometry, harbour structures, fairways and traffic-separation schemes can all shape future motion~\cite{liu2022deeplearning,gao2024graph,ma2025diffusion,ma2025dda}.

Despite these advances, datasets prepared for maritime trajectory forecasting still have four recurring limitations. First, many public AIS resources are released for a \emph{single jurisdiction, port or waterway}---for example the Piraeus and Saronic Gulf release~\cite{tritsarolis2022piraeus}, the Brest-area trajectory synopses~\cite{vespe2018brest}, the Ushant release~\cite{figshare2019ushant}, the heterogeneous maritime surveillance collection~\cite{ray2019hermes} and the Danish-waters abnormal-behaviour set~\cite{dtu2023ais}. This limits controlled evaluation of how a model trained in one maritime region generalises to another~\cite{zhang2022beyond,li2023review}. Second, most datasets are prepared for a \emph{single forecasting horizon}, making it difficult to compare short-term manoeuvring and long-horizon route evolution under a shared data protocol. Third, many releases provide AIS trajectories \emph{without sample-aligned environmental and social context}, whereas context-aware forecasting models require scene geometry, neighbouring agents and other operational covariates~\cite{alahi2016social,salzmann2020trajectron++}. Autonomous-driving research has standardised around large, context-rich, multi-agent forecasting benchmarks~\cite{caesar2020nuscenes,chang2019argoverse,ettinger2021large}; in contrast, few publicly documented maritime datasets combine multi-region AIS trajectories, fixed forecasting splits, multiple horizons and sample-aligned context under one protocol. Fourth, \emph{context provenance is rarely audited}: when environmental context is derived from an OpenStreetMap (OSM) snapshot, map edits made after the AIS period may cause historically valid in-water trajectories to appear inland, introducing hard-to-detect label noise.

\datasetname\ addresses these limitations through construction parity, multi-scale forecasting windows, sample-aligned maritime context and temporal context-consistency auditing. After source-specific schema adaptation, all four regions follow the same core cleaning, segmentation, interpolation, resampling, window-generation, labelling and context-construction steps. The release provides a short-term track and a long-horizon track built from continuous AIS segments, and each trajectory window is linked through a stable sample identifier to environmental rasters, signed-distance fields, vector shoreline objects, scene descriptors, social-neighbour records, anchor-time weather, sea-state, port and traffic attributes, and quality labels. OSM-derived environmental records are audited against the AIS time period they describe; the resulting consistency flags are stored inline with the released samples, and the 2019 Piraeus subset is additionally rebuilt against a contemporaneous historical OSM extract.

\begin{figure}[!htb]
\centering
\includegraphics[width=\linewidth]{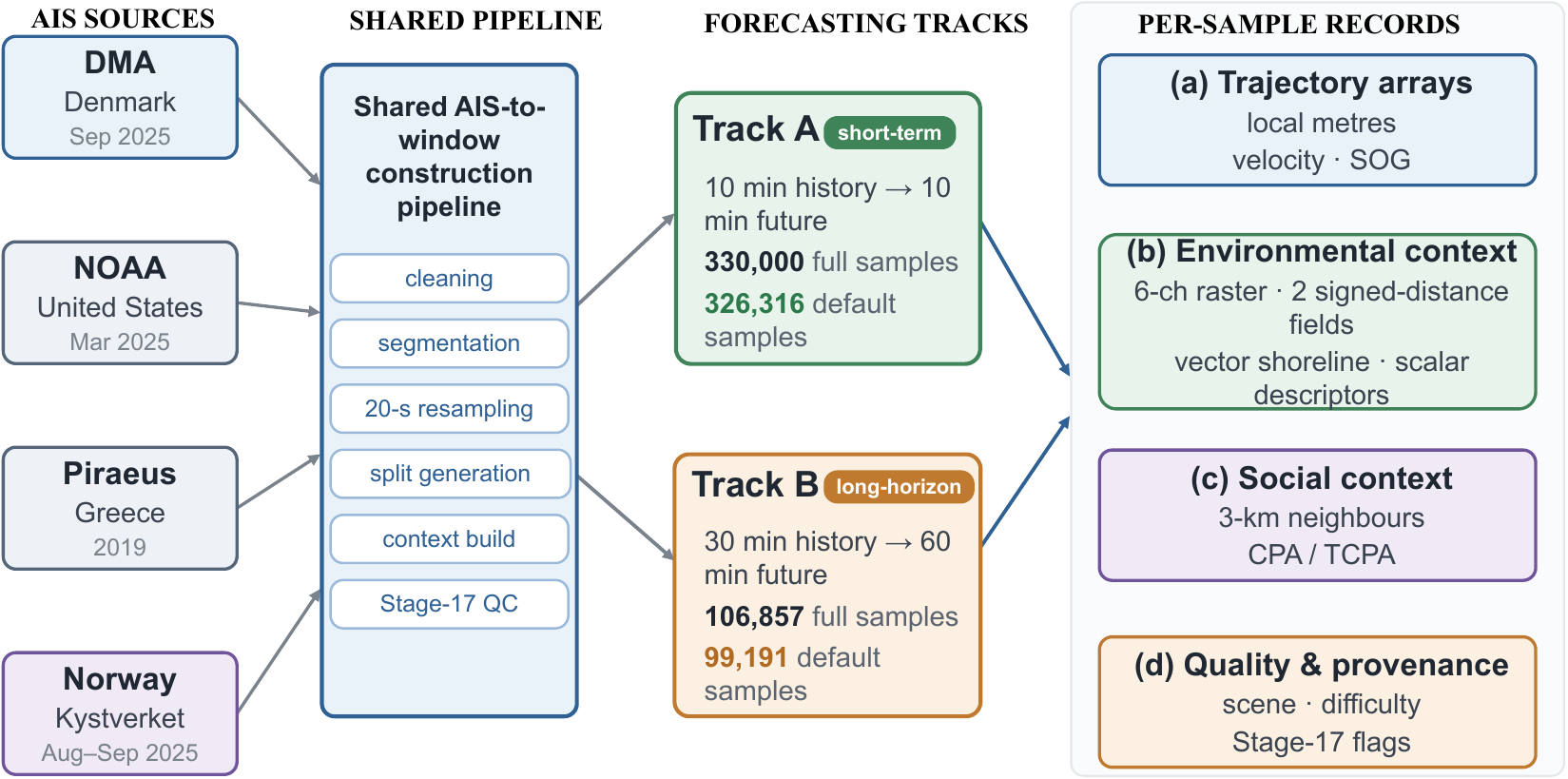}
\caption{\textbf{\datasetname\ release design.} Four public AIS regions are processed by a single shared construction pipeline into two forecasting tracks. \tracka\ provides 10-min-to-10-min short-term prediction windows, whereas \trackb\ provides 30-min-to-60-min long-horizon windows. Each released sample links its trajectory array, six-channel environmental context, social context and quality/provenance records through a stable \texttt{sample\_id}. OSM-temporally consistent samples form the recommended default view; all curated samples remain released, carrying the four inline quality-control flags (full per-sample numerics in side-car files).}
\label{fig:overview}
\end{figure}

Starting from four public AIS feeds covering Denmark, the United States, Greece and Norway (sources and time spans in Table~\ref{tab:source_counts}), \datasetname\ releases two matched forecasting tracks (Fig.~\ref{fig:overview}). \tracka\ provides 10 minutes of history and 10 minutes of future trajectory, with 330{,}000 curated samples and 326{,}316 samples in the recommended OSM-temporally consistent view. \trackb\ provides 30 minutes of history and 60 minutes of future trajectory, with 106{,}857 curated samples and 99{,}191 samples in the recommended consistent view. Together, these records support trajectory-only, environment-aware, interaction-aware and joint-context forecasting, as well as in-domain evaluation, cross-region transfer analysis and long-horizon maritime trajectory modelling. Two conventions apply throughout. First, ``short-term'' and ``long-horizon'' describe the two horizons of this release relative to each other: a 60-minute horizon can cover most of a ferry crossing yet only a short leg of an ocean transit, so comparisons with other work should be stated in minutes. Second, the four cohorts differ in publisher, calendar period, season, fleet and reporting density as well as in geography, so leave-one-region-out evaluation on this dataset measures transfer across a joint source--region--time domain rather than geographic generalisation alone; Usage Notes discusses this in detail.

\section*{Methods}

Some terms are used with a fixed meaning throughout. A \emph{source} (or feed) is one of the four published AIS archives in Table~\ref{tab:source_counts}, not an individual receiver or vessel. A \emph{segment} is a stretch of one vessel's track containing no long reporting gap. A \emph{window} is one forecasting sample, a fixed-length history paired with the future to be predicted; its \emph{anchor} is the last observed point, which serves as the origin of the local coordinate frame and of all context lookups. \emph{20-s resampling} re-expresses each segment on a uniform 20-second time grid, which is what gives every vessel and region the same array shape. A \emph{signed-distance field} (SDF) is an image whose pixels store the distance in metres to the nearest shoreline, negative on land and positive on water, so a model can read how close a vessel is to shore without parsing a map. CPA and TCPA are the closest predicted approach between two vessels and the time until it; they describe an encounter and are not risk labels.

\subsection*{Input AIS sources and licensing}

\datasetname\ is built from four public AIS sources that expose complementary maritime regimes (Table~\ref{tab:source_counts}). All four can be downloaded by anyone without registration or agreement; none was obtained through a private collaboration. The Danish Maritime Authority (DMA) feed covers Danish waters, including the North Sea, Skagerrak, Kattegat and the western Baltic Sea, and was downloaded in October~2025 as the daily archives \texttt{aisdk-2025-09-01.zip} to \texttt{aisdk-2025-09-30.zip} from the open directory \url{https://web.ais.dk/aisdata/}~\cite{dma2016ais}. The NOAA MarineCadastre feed covers United States coastal and inland waters and was downloaded in October~2025 as the daily archives \texttt{AIS\_2025\_03\_01.zip} to \texttt{AIS\_2025\_03\_31.zip} (\url{https://marinecadastre.gov/ais/})~\cite{noaaais}. The Piraeus feed covers the port of Piraeus and the Saronic Gulf, with dense port and ferry traffic, and is the complete open Zenodo release for 2019~\cite{tritsarolis2022piraeus}. The Norwegian feed was retrieved from the Kystverket / Kystdatahuset open web service~\cite{kystverket} in May~2026: one unauthenticated \texttt{POST} per UTC day to \path{https://kystdatahuset.no/ws/api/ais/positions/within-bbox-time} with payload \texttt{\{bbox: "4.0,57.5,12.0,60.5", start, end, minSpeed: 0\}} for the 61 days 2025-08-01 to 2025-09-30, covering the Skagerrak approach, the Oslofjord and the southern Norwegian coast rather than the whole country. The four sources were selected to cover open-water transit, nearshore navigation, port-proximal manoeuvres, ferry-like movement and constrained coastal geometry.

One further Norwegian input is not an open archive and is disclosed here. The Kystdatahuset static-information endpoint requires an account role that anonymous callers lack, so vessel type is missing for many MMSIs. Two unauthenticated fall-backs were used: the service's public \path{ais/realtime/geojson} endpoint, polled repeatedly and aggregated into an MMSI-to-static dictionary, and, for the 445 MMSIs still unresolved, the public vessel-lookup endpoint of VesselFinder (\path{https://www.vesselfinder.com/api/pub/click/<MMSI>}), which returned a type string for 250 of them. Only the derived eight-way class token is retained; no third-party record, text or image is redistributed. This channel matters in practice: 224 of 687 vessels (21{,}327 of 60{,}000 windows) in the Norwegian \tracka\ cohort and 40 of 120 vessels (830 of 2{,}779 windows) in \trackb\ carry a class label of this provenance rather than one from an AIS static message. A per-MMSI provenance table (\path{trajectories_v1/norway_ship_class_label_provenance.csv}) lets users who need a fully open provenance chain exclude those vessels; no other field or feed depends on this channel.

The processed release follows the access conditions and licences of the upstream providers listed in Table~\ref{tab:source_counts}, all of which permit redistribution of processed derivatives with attribution. The Maritime Mobile Service Identity (MMSI) is a vessel identifier used to construct leakage-free splits; although no personal attributes are included, vessel identifiers can sometimes be linked to external registries and are treated here as research identifiers rather than operational monitoring keys.

Table~\ref{tab:source_counts} reports the released sample counts. \trackb\ cohorts are smaller and uneven across feeds because a 30\,+\,60-min window requires at least 90~min of continuous 20-s track after cleaning: such segments are plentiful in the Danish and United States feeds but rare in the ferry-dominated Piraeus feed (1{,}154 samples) and the fjord-constrained Norwegian feed (2{,}779 samples). These small cohorts are released for completeness and for few-shot long-horizon studies; the caption notes their statistical handling.
\begin{table}[!htb]
\centering
\caption{\textbf{Source coverage and released sample counts.} Full counts are all curated windows; filtered counts are the recommended OSM-temporally consistent view. Piraeus rows: wave and swell fields are empty for this cohort because the Open-Meteo marine archive begins on 2022-01-01, while its weather, port and fairway fields are complete; wave fields are also absent for 6.8\% of United States \tracka\ and 36.1\% of \trackb\ samples where the wave-model grid resolves no field. Piraeus and Norway \trackb\ rows: these cohorts are small (132 and 221 test windows, from 22 and 12 vessels), their split proportions deviate from the nominal 80/10/10 allocation because whole vessels are assigned by MMSI hash, and metrics on them must follow the small-cohort rule in Usage Notes. The vessel-disjoint guarantee is exact in every cell.}
\label{tab:source_counts}
\scriptsize
\setlength{\tabcolsep}{3pt}
\resizebox{\linewidth}{!}{%
\begin{tabular}{l l l l r r r r r r}
\toprule
Source & Region & Time span & Licence & \multicolumn{3}{c}{Full split} & Full & Filtered & Retention \\
\cmidrule(lr){5-7}
 & & & & Train & Val & Test & count & default & rate \\
\midrule
DMA \tracka
& Denmark
& 2025-09-01--2025-09-30
& Danish PSI Act
& 120,000 & 15,000 & 15,000 & 150,000 & 148,883 & 99.26\% \\

NOAA \tracka
& United States
& 2025-03-01--2025-03-31
& US public domain
& 48,000 & 6,000 & 6,000 & 60,000 & 59,580 & 99.30\% \\

Piraeus \tracka
& Greece
& 2019-01-01--2019-12-26
& CC BY 4.0
& 48,000 & 6,000 & 6,000 & 60,000 & 59,770 & 99.62\% \\

Norway \tracka
& Norway
& 2025-08-01--2025-09-30
& NLOD 2.0
& 48,000 & 6,000 & 6,000 & 60,000 & 58,083 & 96.81\% \\

\midrule
\textbf{Total \tracka}
& & & &
\textbf{264,000}
& \textbf{33,000}
& \textbf{33,000}
& \textbf{330,000}
& \textbf{326,316}
& \textbf{98.88\%} \\

\midrule
DMA \trackb
& Denmark
& same period
& Danish PSI Act
& 46,744 & 5,414 & 6,000 & 58,158 & 57,713 & 99.24\% \\

NOAA \trackb
& United States
& same period
& US public domain
& 35,893 & 4,725 & 4,148 & 44,766 & 37,612 & 84.02\% \\

Piraeus \trackb
& Greece
& same period
& CC BY 4.0
& 628 & 394 & 132 & 1,154 & 1,154 & 100.00\% \\

Norway \trackb
& Norway
& same period
& NLOD 2.0
& 2,441 & 117 & 221 & 2,779 & 2,712 & 97.59\% \\

\midrule
\textbf{Total \trackb}
& & & &
\textbf{85,706}
& \textbf{10,650}
& \textbf{10,501}
& \textbf{106,857}
& \textbf{99,191}
& \textbf{92.83\%} \\
\bottomrule
\end{tabular}}
\end{table}

\FloatBarrier

\subsection*{AIS-to-window construction pipeline}

\begin{figure}[!htb]
\centering
\includegraphics[width=\linewidth]{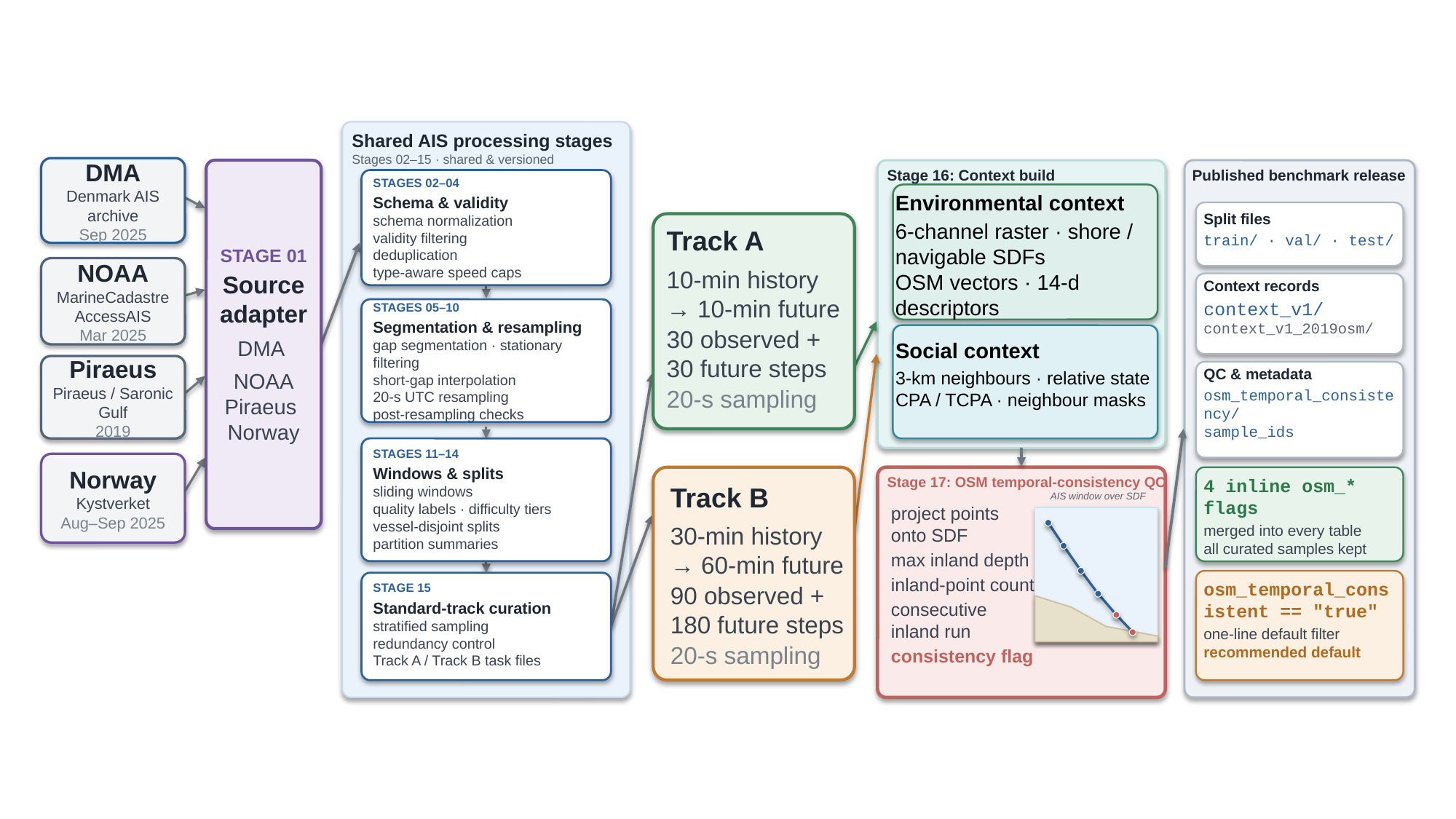}
\caption{\textbf{AIS-to-window construction pipeline.} A source-specific adapter (Stage~01) is followed by shared schema validation and speed capping (Stages~02--04), segmentation, gap handling and 20-s resampling (Stages~05--10), sliding-window generation, quality labelling and vessel-disjoint splitting (Stages~11--14), standard-track curation (Stage~15), environmental and social context construction (Stage~16) and OSM-temporal-consistency checking (Stage~17). A final publish step merges the four Stage-17 flags inline into every released table, so the recommended default view is a one-line filter and no curated samples are deleted.}
\label{fig:pipeline}
\end{figure}

After source-specific schema adaptation, one shared pipeline processes all four regions (Fig.~\ref{fig:pipeline}): Stages~02--15 run from a single versioned Python/YAML configuration, with Stage~15 curating the standard track; Stage~16 builds the per-sample environmental and social context; Stage~17 adds OSM-temporal-consistency control; and a final publish step merges the resulting flags inline into the released files.

\paragraph{Schema normalisation and validity filtering (Stages 01--04).}
Stage~01 emits a canonical 14-column record with fields \texttt{mmsi}, \texttt{t}, \texttt{lat}, \texttt{lon}, \texttt{sog}, \texttt{cog}, \texttt{heading}, \texttt{nav\_status}, \texttt{ship\_type}, \texttt{length}, \texttt{width}, \texttt{draught}, \texttt{imo} and \texttt{source}. AIS itself is globally uniform under ITU-R M.1371; the variation Stage~01 absorbs is introduced by the four published archives, which encode ship type and navigational status differently before release (English text labels for Denmark, numeric ITU codes for the United States, pre-grouped categories for Piraeus, and a column-positional payload with largely unpopulated static fields for Kystdatahuset). Raw ship classes are mapped to a canonical eight-way taxonomy --- \texttt{cargo}, \texttt{tanker}, \texttt{passenger}, \texttt{fishing}, \texttt{tug}, \texttt{service}, \texttt{sailing\_leisure}, \texttt{unknown} --- chosen as the coarsest partition of the ITU code space that is recoverable from all four archives and still separates classes with different speed envelopes, which the per-class caps below require; the full mapping is released as \texttt{taxonomy.py}. For the Norwegian feed, the static-information channels described above reduce the \texttt{unknown} fraction from 58.8\% to 29.6\% on the test split (57.3\% to 31.9\% on train, 66.8\% to 20.5\% on validation). Timestamps are converted to UTC and sorted within each vessel. Stage~02 removes rows missing MMSI, timestamp or coordinates, handles the ITU not-available sentinels (latitude $91^{\circ}$, longitude $181^{\circ}$, COG $360^{\circ}$, heading 511, SOG 102.3~kn) and drops negative SOG. Stage~03 de-duplicates by $(\texttt{mmsi},t)$, keeping the most complete report under a documented completeness score; duplicates come from multi-receiver aggregation and are numerous in the Danish and Greek archives (234.6 and 106.0 million rows removed). Stage~04 applies a 55~kn global hard cap and per-class soft caps (cargo/tanker 35~kn, passenger/ferry 45~kn, fishing 25~kn, tug/service 20~kn). The hard cap is a plausibility bound above the service speed of every AIS Class-A commercial class and removes decoding errors and position jumps only (0.001--0.038\% of reports per feed); the soft caps sit one class-typical margin above each class's service-speed envelope and remove 0.001--1.42\% of reports, most on the Norwegian feed, where the unclassified share is largest. Offending reports are removed rather than clipped, so no fabricated speed enters the release. Table~\ref{tab:params} lists every pipeline threshold with its rationale.

\paragraph{Segmentation, interpolation and resampling (Stages 05--10).}
Stage~05 cuts continuous tracks at time gaps exceeding 600~s (well above the longest nominal Class-A reporting interval of 180~s at anchor, so outages are cut but sparse reporting is not), at non-monotone timestamps and at implausible implied speeds. Stage~06 excludes anchorage- and mooring-dominated subtracks with negligible displacement. Stage~07 linearly interpolates intra-segment gaps up to 120~s (six 20-s steps, bounding the synthetic share of any window) in a local planar frame, with circular interpolation for COG and heading. Stage~08 resamples each segment onto a 20-s UTC grid, the common denominator across archives whose native median reporting intervals are 10, 89, 11 and 8~s (Denmark, United States, Greece, Norway). Stage~09 re-checks for post-resampling spikes, and Stage~10 enforces a minimum of 80 resampled points ($\approx$1{,}580~s), the shortest segment that can supply one \tracka\ window. Two notions of interpolation are recorded per point and released per window. Gap imputation (Stage~07) fills genuine outages and is rare: its mean share of a window is 0.4--2.0\% depending on feed, with a median of zero. Grid interpolation (Stage~08) marks grid instants that fall between two native reports and is common by construction (mean share 0.83--0.97); it is a property of the fixed grid rather than a data defect, but interpolated stretches favour constant-velocity extrapolation, so both ratios should be reported when methods are compared across feeds.

\paragraph{Forecasting windows, quality labels and stable splits (Stages 11--14).}
Stage~11 emits sliding-window samples for two tracks. With sampling interval $\Delta t = 20$~s, \tracka\ fixes $(T_h,T_f)=(30,30)$ points (10~min observation, 10~min prediction) and \trackb\ fixes $(T_h,T_f)=(90,180)$ points (30~min observation, 60~min prediction) on the same continuous segments after a duration prefilter. The sliding stride is 5 points (100~s) for \tracka\ and 30 points (600~s) for \trackb, so candidate windows from one segment overlap heavily by construction; the overlap remaining after curation is quantified in the sampling-frame subsection below. Each sample is expressed in a local metric frame whose origin is the final observed point ($x$ east, $y$ north), and each identifier ends in the window's start index within its parent segment. Stage~12 computes interpolation ratios, displacements, path-efficiency, turning and COG-motion consistency statistics, scene labels (open water, nearshore, constrained waterway, harbour), a quality score and a difficulty score with an easy/medium/hard tier; these are benchmark descriptors rather than navigational-risk labels, and all scalar components are released with every window. The difficulty score is a fixed weighted sum, identical for every feed and both tracks:
\begin{equation}
\label{eq:difficulty}
D = 30\,(1-e_{\mathrm{f}}) + 20\,\Pi\!\Bigl(\tfrac{\bar{\tau}_{\mathrm{f}}}{15^{\circ}}\Bigr) + 15\,\Pi\!\Bigl(\tfrac{\tau_{\mathrm{b}}}{45^{\circ}}\Bigr) + 15\,\rho_{\mathrm{f}} + 10\,\Pi\!\Bigl(\tfrac{o_{\mathrm{f}}}{5}\Bigr) + 10\,\Pi\!\Bigl(\tfrac{r}{0.20}\Bigr),
\end{equation}
where $\Pi(\cdot)$ clamps to $[0,1]$; $e_{\mathrm{f}}$ is path efficiency over the prediction window, $\bar{\tau}_{\mathrm{f}}$ its mean absolute per-step course change, $\tau_{\mathrm{b}}$ the course change across the history/future boundary, $\rho_{\mathrm{f}}$ the fraction of prediction steps below the pause-speed threshold, $o_{\mathrm{f}}$ the percentage flagged as step outliers, and $r$ the gap-imputed fraction. Tier boundaries are absolute and uniform (easy $D<5$, medium $5\leq D<12$, hard $D\geq 12$), so a tier means the same thing in every cohort; the cost is a feed-dependent tier distribution, and users wanting equal-sized tiers within a feed can re-cut on the released \texttt{difficulty\_score}. Stage~13 exports vessel-disjoint \path{train/}, \path{val/} and \path{test/} partitions using a stable MMSI hash, $\texttt{split}(\text{mmsi}) = \mathrm{MD5}(\text{mmsi}) \bmod 10$ (bucket~0 $\to$ validation, bucket~1 $\to$ test, buckets~2--9 $\to$ training), which prevents the same vessel from appearing in more than one split. Stage~14 aggregates per-partition summaries.

\paragraph{Standard-track curation (Stage 15).}
Stage~15 draws the released cohort from the Stage-12 candidate pool by stratified down-sampling, allocating quotas over (vessel group, speed bin, difficulty tier) strata with vessel-group targets (cargo and tanker 62\%, fishing 13\%, passenger and ferry 9\%, sailing 9\%, tug 7\%) and difficulty targets (easy 35\%, medium 40\%, hard 25\%), subject to per-MMSI and per-segment caps. Three details matter here. First, the targets are quota inputs: strata are exhausted and completed by a quality-ranked fill, so the realised \tracka\ composition is easy 37--61\%, medium 27--44\%, hard 12--20\% depending on feed, and the \trackb\ pools are hard-dominated (41--79\% hard) because a 90-minute continuity requirement itself selects long voyages; the realised composition, rather than the targets, describes the release. Second, the caps are cohort-specific: the Danish and United States \tracka\ cohorts use 55 windows per MMSI and 12 per segment on training splits (70 and 20 on evaluation splits), while the smaller Greek and Norwegian \tracka\ cohorts and all \trackb\ cohorts use 300--500 and 60--250, having too few vessels to fill their targets under tight limits; per-cohort values are in each leaf's \path{summary.json}. Third, a nominal index gap between windows of one segment exists but is finer than the stride and never binds, so the per-segment cap is the redundancy control that operates. The curated fractions build balanced cohorts and are not estimates of natural traffic composition. The Danish feed yields 120{,}000 / 15{,}000 / 15{,}000 (train / val / test); the other three each yield 48{,}000 / 6{,}000 / 6{,}000.

\subsection*{Sampling frame and dataset accounting}

A forecasting window is one view of one stretch of one vessel's voyage, and many windows view the same stretch, so window counts alone do not describe how much independent movement the release contains. This subsection therefore reports the release at the vessel, segment and window level; all quantities are computed over the released files by \path{sampling_frame_report.py}, which ships with the code.

The reduction from raw reports to released windows is large and intentional. Per feed, 92--568 million raw reports reduce to 1.3--37 million points on continuous underway 20-s segments long enough to window; those segments emit 0.16--5.6 million candidate windows; Stage~15 keeps 60{,}000--150{,}000 of them (2.7\%, 1.5\%, 36.8\% and 20.2\% of \tracka\ candidates for Denmark, the United States, Greece and Norway). Stage~06, which removes stationary subtracks, and Stage~10, which removes segments too short to window, account for most of the reduction.

Table~\ref{tab:sampling} gives the accounting. In aggregate the 330{,}000 \tracka\ windows come from 9{,}855 vessels and 42{,}536 continuous segments, and the 106{,}857 \trackb\ windows from 4{,}156 vessels and 10{,}500 segments; per-split figures are in each leaf's \path{summary.json}. Contributions are uneven: the per-vessel Gini coefficient runs from 0.34 (Denmark \tracka) to 0.73 (Denmark \trackb), and the most prolific tenth of vessels supplies 18--61\% of a cohort's windows. The Stage-15 caps hold this concentration down. In the Danish \tracka\ cohort 49.8\% of vessels sit at the per-MMSI cap and supply 76.3\% of released windows, so that cohort is cap-limited; in the Greek and Norwegian cohorts the caps rarely bind (1.4\% and 5.7\% of vessels) and the limit is instead how many eligible windows exist.

Because the stride is far shorter than a window, released windows from one segment still overlap heavily after curation: only 1.3--7.6\% of windows have no overlapping partner in the release, and on \tracka\ 85--96\% have a partner sharing at least 90\% of their span. This is usual for sliding-window benchmarks, but it means adjacent windows carry nearly the same information. The nominal window count therefore overstates the number of independent movement events, and intervals computed by resampling windows are too narrow. We measured the size of this effect with a constant-velocity predictor: a bootstrap over whole vessels gives intervals wider than a bootstrap over windows by a design effect of 2--32 across the eight test cells, implying effective sample sizes of about 1{,}240, 1{,}030, 300 and 190 windows on the \tracka\ test splits (Denmark, United States, Greece, Norway) and 250, 180, 62 and 27 on \trackb, against nominal counts of 15{,}000 down to 132. The Norwegian \trackb\ test cell, 221 windows from 12 vessels, cannot support claims resting on differences of a few per cent. Usage Notes states the resulting evaluation rule; the cluster-bootstrap code is released.

\begin{table}[!htb]
\centering
\caption{\textbf{Sampling frame of the release.} Counts aggregate the three splits of each cohort. ``Windows/vessel'' is the median with inter-quartile range; ``at cap'' is the share of vessels that reached the per-MMSI cap, with the share of released windows those vessels contribute in parentheses; ``isolated'' is the share of windows with no temporally overlapping partner from the same segment in the release.}
\label{tab:sampling}
\scriptsize
\setlength{\tabcolsep}{3.5pt}
\resizebox{\linewidth}{!}{%
\begin{tabular}{l l r r r c c c c c}
\toprule
Track & Feed & Windows & MMSIs & Segments & Win/vessel & Gini$_{\mathrm{vessel}}$ & Win/segment & At cap & Isolated \\
\midrule
\multirow{4}{*}{\tracka}
 & Denmark       & 150,000 & 4,014 & 22,615 & 55 (12--55) & 0.34 & 6 (2--12) & 49.8\% (76.3\%) & 3.9\% \\
 & United States &  60,000 & 3,379 &  9,421 & 12 (4--26)  & 0.51 & 5 (2--12) &  6.9\% (22.2\%) & 5.2\% \\
 & Greece        &  60,000 & 1,775 &  6,078 & 19 (9--36)  & 0.58 & 8 (3--15) &  1.4\% (13.2\%) & 1.3\% \\
 & Norway        &  60,000 &   687 &  4,422 & 37 (8--115) & 0.64 & 5 (2--15) &  5.7\% (26.8\%) & 2.1\% \\
\midrule
\multirow{4}{*}{\trackb}
 & Denmark       &  58,158 & 1,922 &  5,452 &  8 (3--24)  & 0.73 & 6 (3--13) &  1.1\% (15.1\%) & 1.3\% \\
 & United States &  44,766 & 1,946 &  4,478 & 11 (4--28)  & 0.60 & 6 (3--13) &  0.1\% (0.9\%)  & 1.5\% \\
 & Greece        &   1,154 &   168 &    296 &  3 (1--6)   & 0.63 & 2 (1--5)  &  0.0\% (0.0\%)  & 7.6\% \\
 & Norway        &   2,779 &   120 &    274 & 11 (4--23)  & 0.65 & 6 (2--12) &  0.8\% (14.4\%) & 2.3\% \\
\bottomrule
\end{tabular}}
\end{table}

\FloatBarrier

\subsection*{Geo-environmental, social and meteorological context}

\begin{figure}[!htb]
\centering
\includegraphics[width=0.86\linewidth]{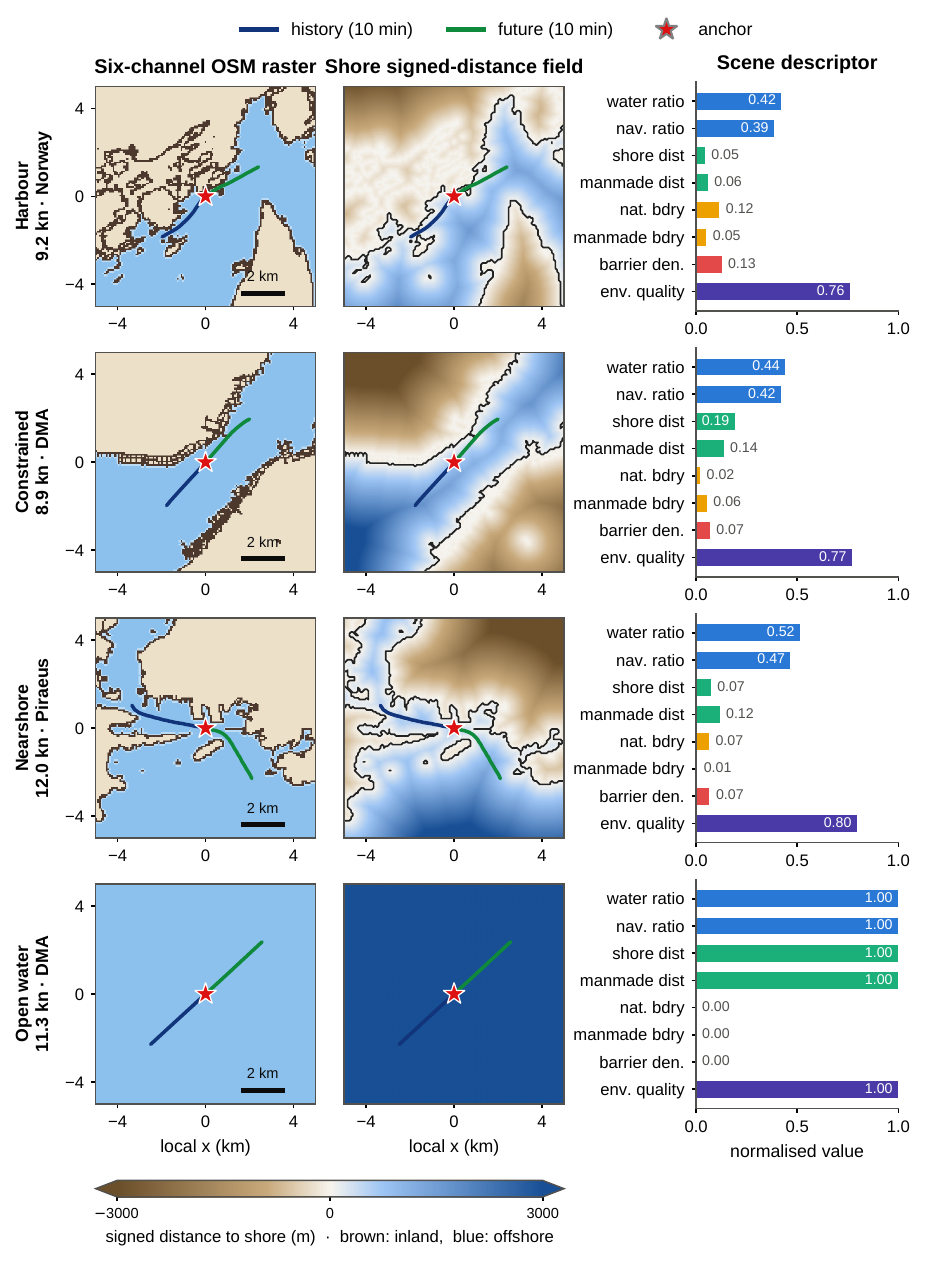}
\caption{\textbf{Paired environmental representations.} One on-water sample is shown for each scene tier. \emph{Left:} six-channel OSM raster visualisation with ego history (blue), future (green) and anchor (star). \emph{Centre:} shore signed-distance field (brown, inland; blue, offshore; black zero contour) with the same trajectory. \emph{Right:} eight local-scene descriptors normalised to $[0,1]$. The three views are aligned by \texttt{sample\_id}; the open-water case illustrates the near-constant-field regime that motivates scene-stratified evaluation.}
\label{fig:env}
\end{figure}

For each sample anchor (the last observed point) the pipeline queries OSM for coastlines, waterways, piers, breakwaters, quays and \texttt{landuse=port} features within a cached tile, projects them into the local frame and clips them to a 5-km context radius. The environmental package (Fig.~\ref{fig:env}) contains a six-channel $128\times128$ raster ($\approx$78~m per pixel; channels: land, water, navigable water, natural boundary, man-made boundary, barrier), two signed-distance fields (distance to shore and distance to navigable water, in metres), clipped vector objects, and a fourteen-dimensional scene descriptor recording scene type, distances, water and navigable ratios, boundary densities, presence flags and an environment-quality score. As Fig.~\ref{fig:env} shows, the representations differ sharply across scene tiers while the open-water tier is often near-constant, which is why Usage Notes recommends scene-stratified rather than aggregate-only evaluation.

\begin{figure}[!htb]
\centering
\includegraphics[width=0.86\linewidth]{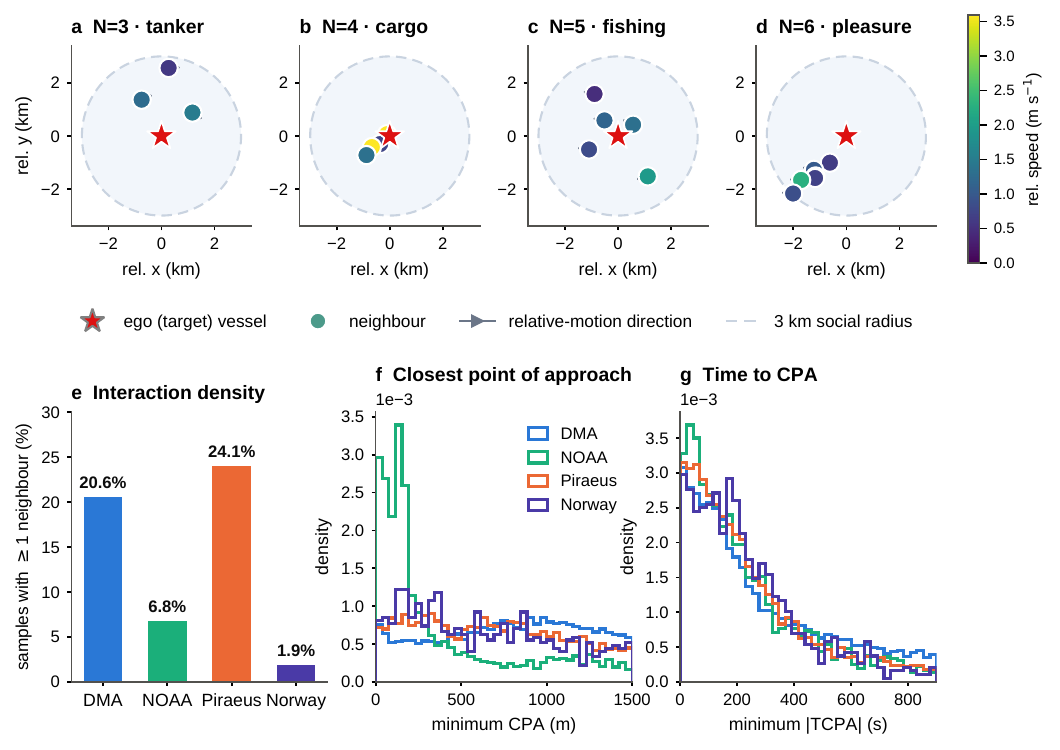}
\caption{\textbf{Social neighbourhood context and interaction statistics.} \textbf{(a--d)}~Four Danish samples with three to six neighbouring vessels inside the 3-km radius (dashed circle), ordered by neighbour count; the ego vessel sits at the origin (star), and neighbours are coloured by relative speed with a short arrow indicating relative-motion direction. \textbf{(e)}~Fraction of samples with at least one neighbour within 3~km, per source. \textbf{(f)}~Minimum CPA and \textbf{(g)}~minimum $|$TCPA$|$ distributions over samples that have at least one neighbour (restricted to CPA~$\leq$~1500~m and $|$TCPA$|~\leq$~900~s). Interaction is dense in port and coastal traffic and rare in open water, motivating neighbour-density stratification whenever a method uses social features.}
\label{fig:social}
\end{figure}

The social package is target-centric (Fig.~\ref{fig:social}a--d). At the anchor timestamp the pipeline retrieves up to ten nearest neighbouring vessels within a 3-km radius and stores, per neighbour, relative position, relative velocity, Euclidean distance, closest point of approach (CPA), time to CPA (TCPA) and validity masks, together with the aggregate \texttt{min\_cpa\_m}, \texttt{min\_abs\_tcpa\_s} and an \texttt{interaction\_candidate} flag. Neighbours are retrieved from the cleaned, resampled trajectory pool, so vessels removed during cleaning never appear as neighbours (the split-integrity boundary this creates is noted in Technical Validation). CPA and TCPA distinguish parallel, crossing and converging motion. Interaction density varies across regions (Fig.~\ref{fig:social}e): the fraction of samples with at least one neighbour within 3~km ranges from 24.1\% for the Piraeus feed and 20.6\% for the Danish feed down to 6.8\% for the United States feed and 1.9\% for the Norwegian feed. Among the samples that have neighbours, the CPA and $|$TCPA$|$ distributions show samples with small estimated closest-approach distances under the adopted relative-motion approximation (Fig.~\ref{fig:social}f,g). Because interaction is rare in open water, neighbour-density stratification is recommended whenever a method consumes social features.

\paragraph{Anchor-time weather, sea-state, port and traffic context.}
Each sample additionally carries fifteen scalar fields evaluated at the anchor time and position (Table~\ref{tab:meteo}). Six weather fields (10-m wind speed and direction, wind direction relative to the vessel's course over ground, 2-m temperature, surface pressure and cloud cover) come from the ERA5 reanalysis via the Open-Meteo archive~\cite{openmeteo,hersbach2020era5}. Four sea-state fields (significant wave height, mean wave direction, mean wave period and swell wave height) come from the ECMWF WAM model via the Open-Meteo marine archive. Two port fields (distance to the nearest port and its name) and three traffic fields (an in-fairway flag, distance to the fairway centreline and an in-traffic-separation-scheme flag) are derived from OSM \texttt{harbour}, \texttt{seamark:type=harbour}, \texttt{seamark:type=fairway} and traffic-separation tags. Empty cells denote absent source data, never imputed values: the marine archive begins on 2022-01-01, so wave fields are empty for the 2019 Piraeus subset while its weather, port and traffic fields are complete. Queries are keyed by anchor time and position, so any interpolation is that of the upstream product; the release pipeline introduces no cross-sample imputation.

\begin{table}[!htb]
\centering
\caption{\textbf{Inline Stage-17 flags and anchor-time context columns.} These fields are carried by every sample in addition to the trajectory, metadata and quality fields. Boolean columns are serialised as lowercase text tokens (\texttt{true}/\texttt{false}) in the released CSVs. The column \texttt{met\_wind\_rel\_heading\_deg} is computed relative to course over ground; its name is retained for schema stability.}
\label{tab:meteo}
\footnotesize
\setlength{\tabcolsep}{4.5pt}
\begin{tabularx}{\linewidth}{@{}l Y l l@{}}
\toprule
Group & Column & Unit & Source \\
\midrule
\multirow{4}{*}{Consistency}
 & \texttt{osm\_temporal\_consistent}    & bool        & Stage 17 \\
 & \texttt{osm\_max\_inland\_depth\_m}    & m           & Stage 17 \\
 & \texttt{osm\_n\_inland\_points}        & count       & Stage 17 \\
 & \texttt{osm\_max\_consec\_inland\_run} & count       & Stage 17 \\
\midrule
\multirow{6}{*}{Weather}
 & \texttt{met\_wind\_speed\_mps}         & m\,s$^{-1}$ & ERA5 (Open-Meteo) \\
 & \texttt{met\_wind\_dir\_deg}           & deg (from)  & ERA5 \\
 & \texttt{met\_wind\_rel\_heading\_deg}  & deg         & derived (wind dir $-$ COG) \\
 & \texttt{met\_temperature\_c}           & $^{\circ}$C & ERA5 \\
 & \texttt{met\_pressure\_hpa}            & hPa         & ERA5 \\
 & \texttt{met\_cloud\_cover\_pct}        & \%          & ERA5 \\
\midrule
\multirow{4}{*}{Sea state}
 & \texttt{sea\_wave\_height\_m}          & m           & ECMWF WAM \\
 & \texttt{sea\_wave\_dir\_deg}           & deg (to)    & ECMWF WAM \\
 & \texttt{sea\_wave\_period\_s}          & s           & ECMWF WAM \\
 & \texttt{sea\_swell\_wave\_height\_m}   & m           & ECMWF WAM \\
\midrule
\multirow{2}{*}{Port}
 & \texttt{port\_nearest\_dist\_km}       & km          & OSM harbour \\
 & \texttt{port\_nearest\_name}           & text        & OSM \texttt{name} \\
\midrule
\multirow{3}{*}{Fairway / TSS}
 & \texttt{in\_fairway}                   & bool        & OSM fairway \\
 & \texttt{dist\_to\_fairway\_m}          & m           & OSM fairway \\
 & \texttt{in\_tss}                       & bool        & OSM separation tags \\
\bottomrule
\end{tabularx}
\end{table}

\FloatBarrier

\subsection*{OSM-temporal-consistency quality control}

\begin{figure}[!htb]
\centering
\includegraphics[width=\linewidth]{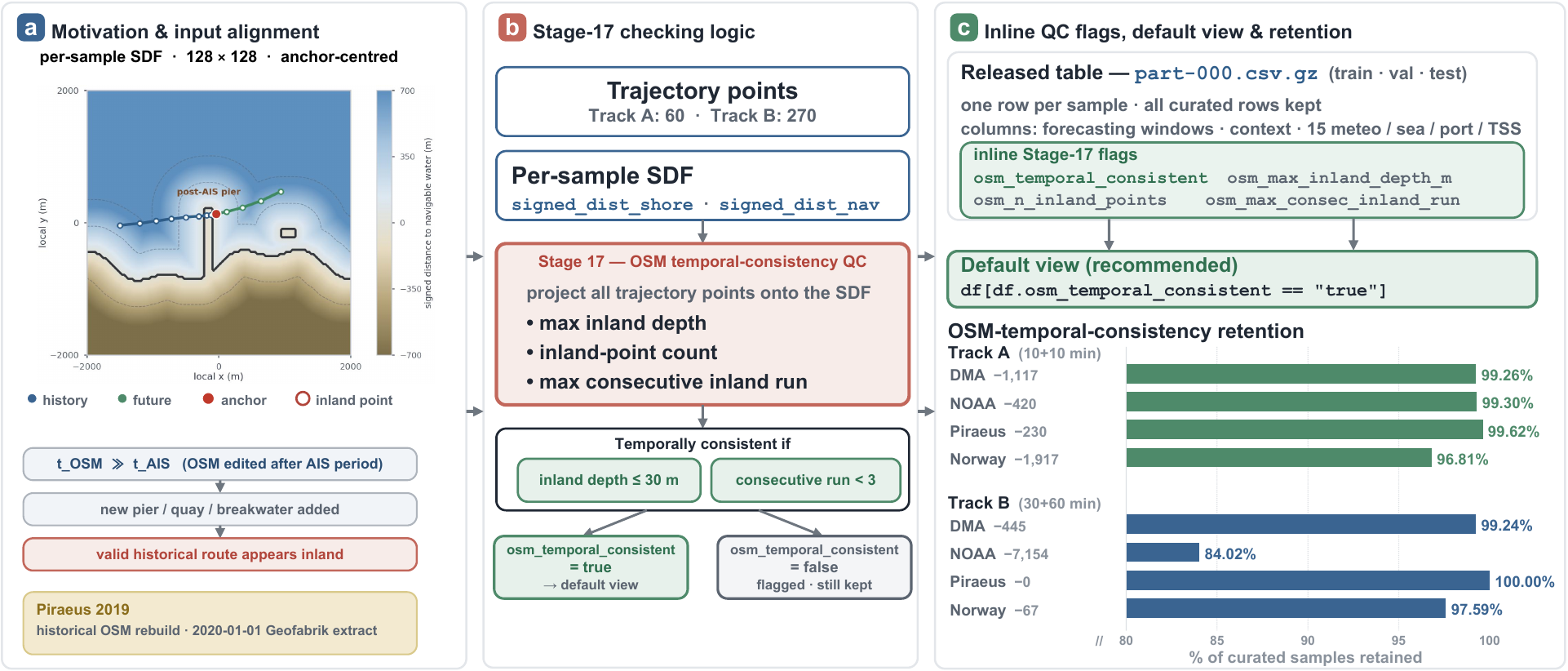}
\caption{\textbf{Stage-17 OSM-temporal-consistency checking.} \textbf{(a)}~Motivation: features added to OSM after the AIS period (for example a post-2019 pier) can make a valid historical route appear inland on a later snapshot; the Piraeus 2019 subset is therefore rebuilt against a 2020-01-01 historical extract. \textbf{(b)}~Checking logic: all trajectory points are projected onto the per-sample signed-distance field, and a sample is consistent when the inland depth and consecutive-inland-run tests both pass. \textbf{(c)}~The four flags are stored inline in each released table; the recommended default view is a one-line filter, and feed-level retention is at least 96.8\% on every \tracka\ feed and every \trackb\ feed except the United States \trackb\ (84.0\%, mainly associated with dock-side and port-proximal berthing cases).}
\label{fig:stage17}
\end{figure}

OSM is a living map: piers, quays, breakwaters and harbour structures added after an AIS period can cause a historically valid in-water trajectory to appear inland when checked against a later OSM snapshot. Stage~17 makes this failure mode measurable (Fig.~\ref{fig:stage17}). For every sample, trajectory points that can be evaluated on the per-sample $128\times128$ \path{signed_dist_shore} field are projected onto that field, and three quantities are recorded: \path{osm_max_inland_depth_m} (deepest inland penetration), \path{osm_n_inland_points} (number of points with negative shore distance) and \path{osm_max_consec_inland_run} (longest consecutive inland run). The sidecar files also report \path{n_uncheckable_points}, which records trajectory points that could not be evaluated on the per-sample field. A sample is flagged temporally consistent when
\begin{equation}
\texttt{osm\_max\_inland\_depth\_m} \leq 30\,\mathrm{m} \quad \text{and} \quad \texttt{osm\_max\_consec\_inland\_run} < 3 .
\end{equation}
The 30-m tolerance is intended to absorb small boundary-alignment errors while still flagging sustained inland penetration: it acts on the metric signed-distance values rather than on pixel counts, and the consecutive-run condition requires at least three successive inland points ($\geq$40~s at the 20-s sampling interval), so isolated projection artefacts near the shoreline do not flag a sample on their own. These two defaults define the recommended view only; because the full per-sample numerics are retained in sidecar CSVs under \path{osm_temporal_consistency/}, users can re-derive stricter or looser consistency views under alternative thresholds without rebuilding the dataset. The four flag fields are merged inline into every released sample.

\paragraph{Stage 17 in curation and in deployment.}
Stage~17 is an offline curation step; nothing in it runs at inference time. It removes one specific form of label noise: when the map snapshot post-dates the AIS observations, infrastructure added in between makes a valid in-water track appear to cross land, and a context-conditioned model trained on such pairs learns that vessels may traverse barriers. A model trained on the consistent view learns the relation between shoreline geometry and motion rather than the geometry of one snapshot, so a model deployed in a port whose layout has changed needs only a current map as inference context; no retraining or dataset rebuild follows a map update, and the audit is re-run only when a new historical archive is added. This argument assumes a deployment map about as complete as OSM in the four release regions, which sparsely mapped waters may not satisfy.

\paragraph{Piraeus 2019 historical-OSM rebuild.}
Because the Piraeus AIS year (2019) precedes the current OSM snapshot by several years, the Piraeus environmental context is rebuilt against the Geofabrik archive \texttt{greece-200101.osm.pbf} (185~MB, MD5 \code{9c6da7651e624ab182c20d0d629d5e8c})~\cite{geofabrik} and shipped under \path{context_v1_2019osm/}; the current-OSM context is retained alongside it for ablation. The inline consistency flag for the Piraeus subset is computed against this historical snapshot, which preserves twelve \tracka\ windows (8 train, 4 test) that the current snapshot would otherwise flag as inland owing to piers built after 2020.

\paragraph{Failed-tile refill for the Danish and Norwegian feeds.}
An earlier OSM build silently failed on 188 Danish and 184 Norwegian tiles owing to Overpass HTTP 406/504 errors and padded the affected anchors with an all-water sentinel. These tiles are refilled from the Geofabrik archives \texttt{denmark-260101.osm.pbf} (459~MB) and \texttt{norway-260101.osm.pbf} (1.36~GB), recovering the 50 Danish and 84 Norwegian tiles that contain genuine coastline or harbour features; the remaining failed tiles fall in open sea (North Sea, Baltic and open ocean), where the all-water field is the correct signal, so only two Danish and two Norwegian tiles remain genuinely unresolved. The rebuild restores the true scene distribution the failed-tile placeholders had hidden: on the Norwegian training split, \texttt{open\_water} samples drop from 47{,}695 to 34{,}888, \texttt{nearshore} rises from 168 to 10{,}113, and \texttt{harbour} appears for the first time at 1{,}320 samples. This correction is the main reason the Norwegian \tracka\ consistency rate (96.81\%) is lower than the other feeds: samples that were previously mislabelled consistent because their fields were uniform all-water sentinels are now correctly audited.

\subsection*{Parameter registry}

Table~\ref{tab:params} lists every user-settable threshold of the pipeline with the reason for its value. Where a value is a convention rather than an optimum the entry says so; none was tuned against forecasting accuracy, since the pipeline was frozen before the trainability check was run. The table is generated from the shared YAML configuration by a released script, and any value can be changed by editing that one file and re-running the public pipeline.

\begin{table}[!htb]
\centering
\caption{\textbf{Pipeline parameters and rationale.} Values apply to all four feeds except the Stage-15 caps, which are cohort-specific (Stage-15 paragraph; per-cohort values in each leaf's \texttt{summary.json}).}
\label{tab:params}
\scriptsize
\setlength{\tabcolsep}{4pt}
\begin{tabularx}{\linewidth}{@{}c l l Y@{}}
\toprule
Stage & Parameter & Value & Rationale \\
\midrule
02 & Not-available sentinels & lat $91^{\circ}$, lon $181^{\circ}$, COG $360^{\circ}$, hdg 511, SOG 102.3 kn & ITU-R M.1371 ``no data'' encodings; removal keeps them out of kinematic statistics. \\
04 & Hard speed cap & 55 kn & Plausibility bound above every Class-A commercial service speed; removes decoding errors and position jumps (0.001--0.038\% of reports). \\
04 & Soft speed caps & 35 / 45 / 25 / 20 kn by class & One class-typical margin above each class's service-speed envelope; conventional, applied by removal not clipping (0.001--1.42\% of reports). \\
05 & Segmentation gap & 600 s & Above the longest nominal Class-A interval (180 s at anchor): cuts outages, not sparse reporting. \\
05 & Implied-speed cut & $1.4\times$ applicable cap & Removes jumps needing speeds the class cannot reach; margin absorbs timestamp jitter. \\
06 & Stationarity cut & $<$150 m over 1{,}200 s & Moored subtracks carry no forecastable motion and would dominate the easy tier. \\
07 & Max imputed gap & 120 s & Six 20-s steps; bounds the synthetic share of a window. \\
08 & Resampling grid & 20 s & Common denominator of native intervals spanning 8--89 s; retains manoeuvring detail. \\
10 & Min segment length & 80 pts (\tracka), 270 pts (\trackb) & Shortest segment supplying one window of that track. \\
11 & Window span / stride & 60/5 pts (\tracka), 270/30 pts (\trackb) & Design commitment; short stride gives Stage 15 a dense pool, at the cost of heavy overlap (Table~\ref{tab:sampling}). \\
12 & Difficulty weights & 30/20/15/15/10/10, Eq.~\eqref{eq:difficulty} & Dominated by future-path geometry, which governs short-horizon predictability. \\
12 & Tier boundaries & $D{=}5$, $D{=}12$ & Absolute and uniform, so tiers are comparable across feeds; distribution is then feed-dependent. \\
13 & Split hash & MD5(mmsi) mod 10 & Deterministic and vessel-disjoint with no lookup table; small cohorts deviate from 80/10/10. \\
15 & Group / difficulty targets & 62/13/9/9/7\%; 35/40/25\% & Quota inputs giving each class a usable size; realised fractions differ and are reported. \\
15 & Per-MMSI / per-segment caps & 55--500 / 12--250, cohort-specific & Redundancy control; tight where the pool is large, loose where it is not (binding rates in Table~\ref{tab:sampling}). \\
16 & Context radius / raster & 5 km, $128{\times}128$ ($\approx$78 m px) & Conventional; resolves pier-scale structure at small tensor size; not tuned. \\
16 & Social radius / cap & 3 km, $\leq$10 neighbours & Spans a CPA-relevant encounter horizon; cap bounds tensor width, reached by ${\leq}0.07\%$ of samples. \\
17 & Inland tolerance / run & 30 m; $\geq$3 pts ($\geq$40 s) & Absorbs shoreline-vectorisation error at the 78-m pixel scale; run condition rejects isolated artefacts. \\
\bottomrule
\end{tabularx}
\end{table}

\FloatBarrier

\section*{Data Records}

\begin{figure}[!htb]
\centering
\includegraphics[width=\linewidth]{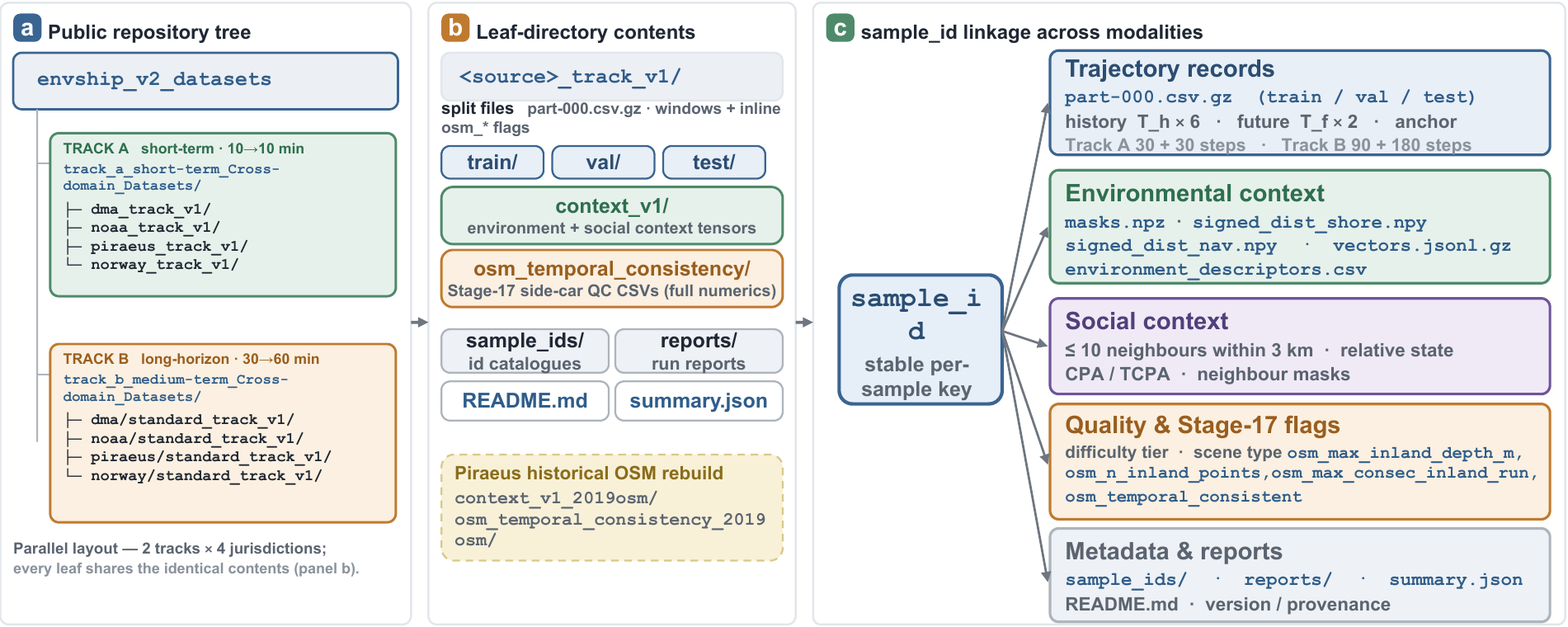}
\caption{\textbf{Repository layout and sample-level linkage.} \textbf{(a)}~The two-track public tree, with four regional leaves per track. \textbf{(b)}~Every leaf shares an identical structure: gzipped per-split tables, the \texttt{context\_v1/} environment and social tensors, Stage-17 side-cars, sample-id catalogues, reports and metadata; Piraeus additionally ships the 2019 historical-OSM context. \textbf{(c)}~A stable \texttt{sample\_id} aligns the trajectory record, environmental context, social context, quality/Stage-17 flags and metadata for each sample.}
\label{fig:repo}
\end{figure}

The processed dataset is deposited as a frozen Zenodo record~\cite{ma2026maris_data} at \zenodourl\ (DOI: \zenododoi), packaged as nine MD5-checksummed tar archives (49.7~GB), and mirrored as a browsable directory tree on the Hugging Face Hub (\dataurl; the repository name is retained for compatibility with released loaders). The dataset is organised as two track roots, each holding one leaf directory per source, with a stable \texttt{sample\_id} linking every modality of every sample; the directory names are shown in Fig.~\ref{fig:repo} and documented in the included \texttt{DATA\_CARD.md}. The top level additionally provides the licence, notice, data-card, citation and changelog files, a folder of baseline model weights and shared utility scripts.

\subsection*{Per-sample schema}

Each row of a per-split table (\path{train/}, \path{val/}, \path{test/}; Table~\ref{tab:record_groups}) is one forecasting sample. Core fields include identifiers (\texttt{sample\_id}, \texttt{mmsi}, \texttt{segment\_id}, \texttt{ship\_type}, \texttt{ship\_class}, plus unified ship-class columns on the Greek and Norwegian feeds), UTC timing (\texttt{hist\_end\_ts}, \texttt{pred\_end\_ts}), local-metre geometry (\texttt{hist\_\{x,y\}\_json}, \texttt{fut\_\{x,y\}\_json}), kinematic and cyclic motion arrays (speed, course, heading and periodic time encodings), quality scalars (interpolation ratios, displacements, \texttt{quality\_tier}, \texttt{split}), scene labels, the four inline Stage-17 consistency fields and the fifteen anchor-time context scalars of Table~\ref{tab:meteo}. \tracka\ histories and futures have shapes $30\times6$ and $30\times2$; \trackb\ histories and futures have shapes $90\times6$ and $180\times2$. The complete column list for each feed is given in its \texttt{summary.json}.

\subsection*{Per-sample context artefacts}

The per-sample context tensors live under each leaf's \path{context_v1/} tree (and \path{context_v1_2019osm/} for Piraeus). The environment records comprise the six-channel masks (\path{masks.npz}, an $(N,6,128,128)$ \texttt{uint8} array under the key \texttt{masks}), the two signed-distance fields (\path{signed_dist_shore.npy} and \path{signed_dist_nav.npy}, $(N,128,128)$ \texttt{float16}, metres), \path{sample_ids.npy} for row alignment, the clipped OSM polylines (\path{vectors.jsonl.gz}) and the fourteen scene scalars (\path{environment_descriptors.csv}). The social records (\path{social_features.csv}) hold up to ten neighbours with relative position, relative velocity, distance, CPA and TCPA. A merged \path{augmented/} table joins all per-sample fields for single-call loading. The Stage-17 sidecars under \path{osm_temporal_consistency/} retain the full numerics, including \texttt{any\_anchor\_inland}, \texttt{anchor\_inland\_depth\_m} and \texttt{n\_uncheckable\_points}. Table~\ref{tab:record_groups} summarises the record groups and their locations within a leaf; the complete tree is listed in \texttt{DATA\_CARD.md}.

\begin{table}[!htb]
\centering
\caption{\textbf{Main record groups in each released leaf directory.} Paths are shown relative to a regional leaf such as \texttt{track\_a\_short-term.../dma\_track\_v1/}.}
\label{tab:record_groups}
\small
\begin{tabularx}{\linewidth}{p{0.22\linewidth} p{0.34\linewidth} Y}
\toprule
Record group & Example path & Description \\
\midrule

Split records & \path{train/part-000.csv.gz}, \path{val/...}, \path{test/...} & Official forecasting samples: local trajectory arrays, metadata, quality labels, inline Stage-17 flags and anchor-time context. \\
Sample identifiers & \path{sample_ids/} & Stable sample ordering and cross-file alignment for split tables, tensors and context files. \\
Environmental rasters & \path{context_v1/environment/rasters/<split>/masks.npz} & Six-channel local OSM-derived masks stored under the key \path{masks}. \\
Signed-distance fields & \path{context_v1/environment/rasters/<split>/signed_dist_shore.npy}, \path{.../signed_dist_nav.npy} & Dense distance-to-shore and distance-to-navigable-water fields in metres. \\
Vector objects & \path{context_v1/environment/vectors/<split>/vectors.jsonl.gz} & Clipped shoreline, waterway, pier, quay, breakwater and port objects in local coordinates. \\
Scalar descriptors & \path{context_v1/environment/features/<split>/environment_descriptors.csv}, \path{context_v1/social/features/<split>/social_features.csv} & Scene, distance, density and CPA/TCPA descriptors. \\
OSM consistency & \path{osm_temporal_consistency/} & Stage-17 QC reports and sidecar consistency numerics. \\
Trajectory segments & \path{trajectories_v1/<region>/segments/} & Cleaned 20-s continuous segments shared by both tracks. \\
Window linkage & \path{trajectories_v1/<region>/window_to_segment_map.csv.gz} & Position of each released window in its parent segment; per-segment index. \\
Metadata and reports & \path{summary.json}, \path{reports/}, and optional \path{README.md} & Per-leaf documentation, counts, provenance and summary statistics. \\
\bottomrule
\end{tabularx}
\end{table}

\FloatBarrier

\subsection*{Trajectory-level records and window linkage}

To assess dependence, relate the two tracks, or build windows the release does not provide, users need the voyages behind the windows; all four upstream licences permit redistributing processed derivatives with attribution, so this layer is released. \path{trajectories_v1/<region>/} holds the cleaned, deduplicated, gap-segmented, 20-s-resampled continuous segments from which both tracks were windowed, stored once per region because both tracks draw on one segment pool: 49{,}762 segments and 22.9~million points in total (611~MB compressed; 26{,}389 / 12{,}785 / 6{,}131 / 4{,}457 segments for Denmark, the United States, Greece and Norway). Each region directory holds \path{segments/<split>/segments.csv.gz} (segment points with per-point gap-imputed and grid-interpolated flags; a segment inherits its vessel's split, so the vessel-disjoint guarantee carries over), \path{window_to_segment_map.csv.gz} (one row per released window of either track, locating it in its parent segment by start, anchor and end index and fractional position, with its difficulty and quality scores) and \path{segment_index.csv} (per-segment duration, point count, interpolated fractions, bounding box and windows contributed per track). The mapping shows that 3{,}274 segments and 2{,}611 vessels contribute to both tracks, and flags them; on these, short- against long-horizon behaviour can be compared on exactly matched voyages. The Norwegian directory adds the class-label provenance table described in Methods. Only segments contributing at least one released window are included; the public pipeline regenerates the rest from the pinned inputs.

\subsection*{Cross-region data overview}

\begin{figure}[!htb]
\centering
\includegraphics[width=\linewidth]{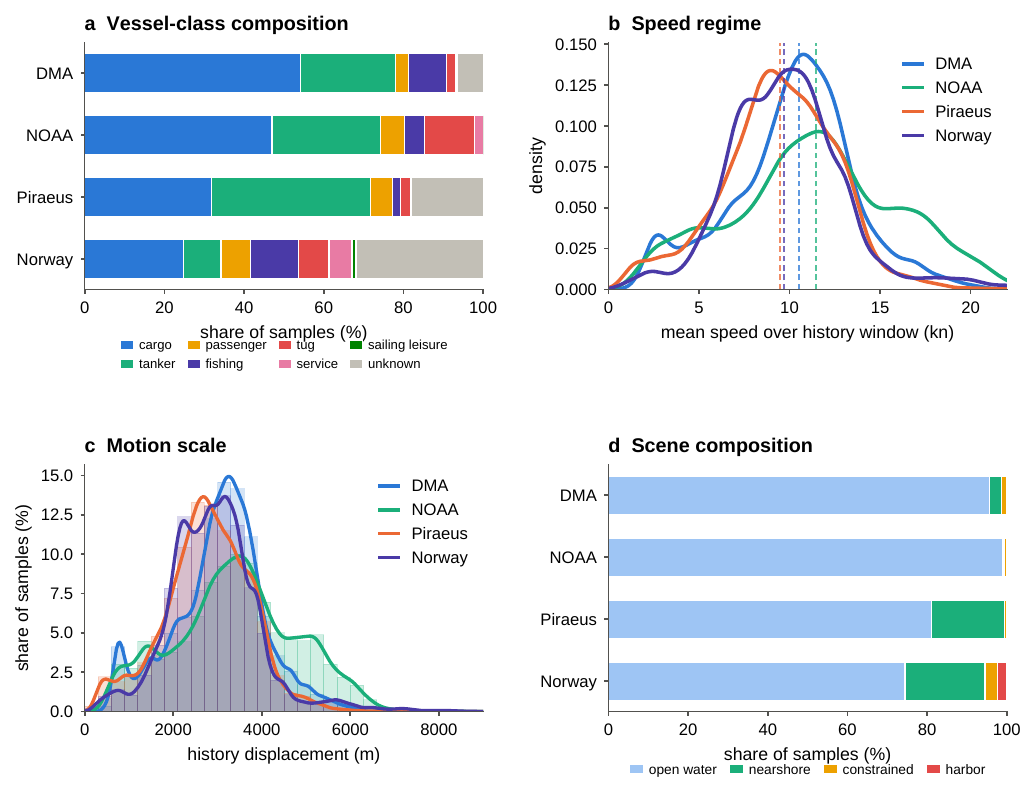}
\caption{\textbf{Cross-region composition of \datasetname.} \textbf{(a)}~Vessel-class composition per source after Stage-15 curation (unified eight-way taxonomy). \textbf{(b)}~Distribution of mean speed over the observation window. \textbf{(c)}~Distribution of history displacement. \textbf{(d)}~Scene-tier composition per source. The four regions cover distinct fleet mixes, speed regimes and scene distributions under one construction protocol. No wave or swell field exists for the 2019 Greek cohort, whose source archive begins in 2022.}
\label{fig:composition}
\end{figure}

The four regions were selected to span complementary maritime regimes, and the released samples make that diversity explicit (Fig.~\ref{fig:composition}); the statistics in this overview are computed on the training split of each source using the canonical eight-way ship-class label. Vessel-class composition differs across the released cohorts: the Danish cohort is cargo-dominated, the Piraeus cohort is tanker-heavy, and the Norwegian cohort is the most heterogeneous, with a substantial fishing and service-vessel share and a larger unclassified fraction inherited from sparser static reports (Fig.~\ref{fig:composition}a). These shares describe the post-curation cohorts: they reflect the interaction of the Stage-15 vessel-group targets with each fleet's classified fraction and should not be read as the natural traffic composition of each region (the Saronic Gulf, for example, also carries dense ferry traffic that the per-group caps limit in the curated cohort). The speed and motion-scale distributions overlap but are not identical---the United States feed carries a heavier high-speed and long-displacement tail from open-ocean transits (Fig.~\ref{fig:composition}b,c). Scene composition confirms that the dataset is dominated by open-water motion (matching the broadcast geography of AIS) while retaining a meaningful nearshore and constrained-waterway minority that is largest for the port- and fjord-dominated Piraeus and Norwegian feeds (Fig.~\ref{fig:composition}d); because environmental context is most informative in exactly these minority scenes, all scene components are released so that users can stratify or resample as needed.

\begin{figure}[!htb]
\centering
\includegraphics[width=\linewidth]{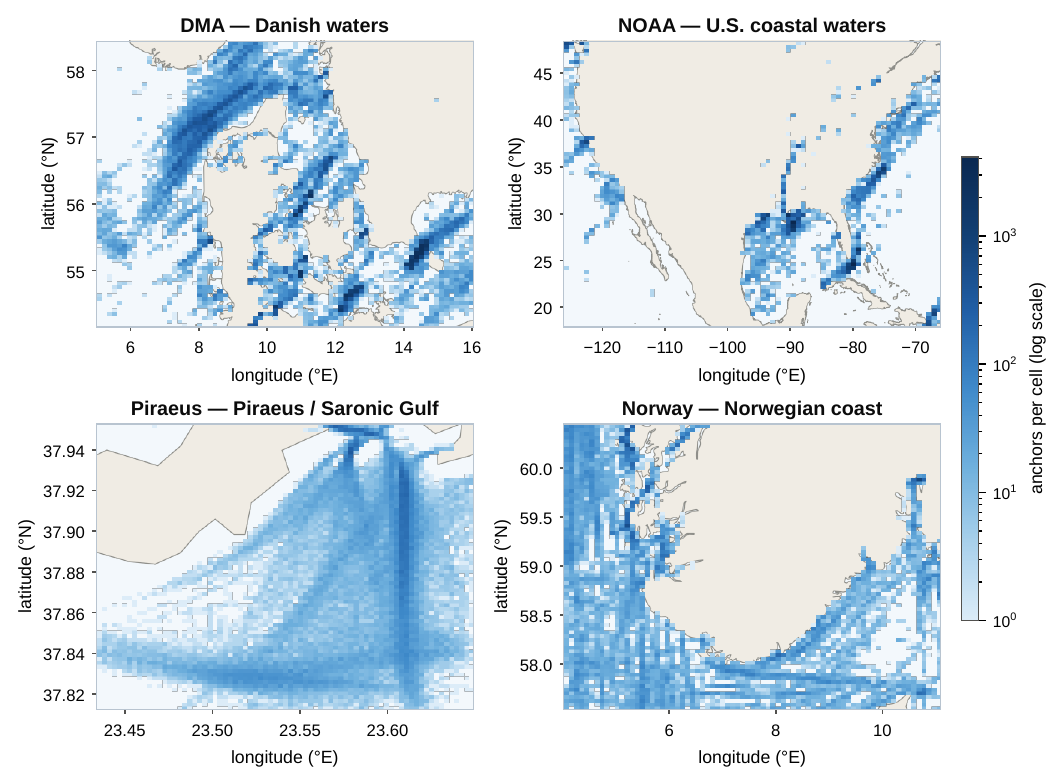}
\caption{\textbf{Geographic coverage of sampled anchors.} Per-source log-density of anchor positions (the last observed point of each window), with Natural Earth 10\,m coastlines overlaid and land lightly filled so that unsampled water is distinguishable from land; the coastline is coarse at the scale of the Piraeus panel and serves as orientation there. Each panel uses its own 1st--99th percentile axis window. Longitudes are signed east-positive, so negative values in the United States panel are western longitudes.}
\label{fig:geographic}
\end{figure}

The geographic footprint of the sampled anchors traces the operational envelope of each source (Fig.~\ref{fig:geographic}): compact and channel-structured in Danish and Greek waters, continental-scale across the United States coasts, and fjord-following along the Norwegian coast. The density maps also illustrate traffic-lane patterns that may influence forecasting performance and highlight the distinct spatial extent each source contributes to the multi-region release.

\subsection*{Data Availability}

The \datasetname\ dataset is available at Zenodo, \url{https://doi.org/10.5281/zenodo.22133156}~\cite{ma2026maris_data}, and mirrored for browsable access at \url{https://huggingface.co/datasets/mark000071/envship_v2_datasets}. The deposit contains the two forecasting tracks with their per-sample context tensors and Stage-17 side-cars, the region-level trajectory segments with the window-to-segment mapping, and per-leaf documentation; the organisation is described in Data Records and in the included \texttt{DATA\_CARD.md}. Input provenance is given in Methods. The processed dataset is released under CC~BY~4.0, with the exception of the OpenStreetMap-derived vector geometry (\path{context_v1/environment/vectors/}), which is distributed under ODbL~1.0~\cite{openstreetmap}. Upstream sources and their attribution requirements are listed in Table~\ref{tab:source_counts} and \texttt{NOTICE.md}; users should preserve the upstream attributions and cite the data record~\cite{ma2026maris_data}.

\FloatBarrier
\section*{Technical Validation}

Technical validation examines whether the released records are internally consistent, whether the partitions are vessel-disjoint and whether the released artefacts load and align as documented. We report four data-quality checks---construction consistency, a temporal-consistency audit, split integrity, and provenance and reproducibility---followed by a trainability check intended to verify usability for the stated forecasting tasks.

\subsection*{Construction and consistency checks}

Validation begins during construction: schema checks verify the canonical fields, motion-plausibility checks remove invalid jumps and type-inconsistent speeds, segmentation keeps isolated corrupt messages from contaminating valid subtracks, and interpolation ratios, continuity flags, path-efficiency, turning and COG-motion statistics are recorded for every sample. Context checks verify anchor-centred transforms, raster/SDF alignment, sample-id ordering and the social-neighbour radii and CPA/TCPA descriptors. \texttt{verify\_v2\_artifacts.py} checks array shapes, CSV-to-tensor row alignment and flag-column presence across all released splits.

\subsection*{Temporal-consistency audit}

Applying the Stage-17 flag to every sample quantifies how well each environmental signal aligns with the trajectory it describes (Table~\ref{tab:consistency}). On \tracka, 96.8--99.6\% of samples per feed are temporally consistent; on \trackb\ the rate exceeds 97\% everywhere except the United States feed (84.0\%), where inspection and port-distance metadata attribute most flagged cases to dock-side or port-proximal berthing rather than processing failures --- they remain available because the flag is stored inline rather than used to delete rows. Aggregate retention under the recommended filter is 326{,}316 / 330{,}000 (98.88\%) on \tracka\ and 99{,}191 / 106{,}857 (92.83\%) on \trackb\ (Fig.~\ref{fig:stage17}c). The audit also validates the failed-tile refill: fields that were uniform all-water sentinels are now correctly identified as inland-penetrating, which is why the Norwegian \tracka\ rate is the lowest of the four.

\begin{table}[!htb]
\centering
\caption{\textbf{Temporal-consistency rates per feed.} Values are the fractions of samples flagged \texttt{osm\_temporal\_consistent}. The \tracka\ columns give per-split and feed-level rates; the \trackb\ column gives the feed-level rate. These rates correspond to the filtered/default counts in Table~\ref{tab:source_counts} and to the retention panel in Fig.~\ref{fig:stage17}c. The Piraeus/Greece feed is evaluated against the 2020-01-01 historical OSM snapshot.}
\label{tab:consistency}
\small
\setlength{\tabcolsep}{6pt}
\begin{tabular}{l c c c c c}
\toprule
& \multicolumn{4}{c}{\tracka} & \trackb \\
\cmidrule(lr){2-5}\cmidrule(lr){6-6}
Feed & Train & Val & Test & Overall & Overall \\
\midrule
Denmark       & 99.26\% & 99.19\% & 99.25\% & 99.26\% & 99.24\% \\
United States & 99.38\% & 99.17\% & 98.77\% & 99.30\% & 84.02\% \\
Greece        & 99.59\% & 99.80\% & 99.63\% & 99.62\% & 100.0\% \\
Norway        & 96.63\% & 97.43\% & 97.55\% & 96.81\% & 97.59\% \\
\bottomrule
\end{tabular}
\end{table}

\subsection*{Split integrity}

The vessel-disjoint hash assigns each MMSI to exactly one split, and a direct check over the released files confirms that no MMSI appears in more than one partition for any feed or track. Because the hash depends only on the MMSI, the 2{,}611 vessels present in both tracks occupy the same split in each, so training on \tracka\ and evaluating on \trackb\ leaks nothing, and the released segments inherit their vessel's split. The guarantee applies to ego vessels: a vessel can be a social neighbour of a training window and the ego of a test window, which is standard in interaction-aware benchmarks but worth noting when auditing information flow.

\subsection*{Provenance and reproducibility}

Every external input is documented with a fixed identifier: the AIS feeds are pinned to the time spans of Table~\ref{tab:source_counts}, and the historical OSM archives are pinned by size and checksum (for example \texttt{greece-200101.osm.pbf}, 185{,}245{,}296~bytes, MD5 \code{9c6da7651e624ab182c20d0d629d5e8c}). Because OSM is continuously edited, context built from live Overpass queries reflects the state of the map at retrieval time; the released context tensors therefore constitute the frozen environmental inputs of the benchmark, and exact context regeneration is guaranteed only when the pinned Geofabrik snapshots and the build-time tile caches are used. Given these fixed inputs, the build scripts documented in Code Availability regenerate the released tables deterministically.

\subsection*{Trainability check}

To check that the released splits and context artefacts can be used as documented, we exercised the dataset end-to-end with standard forecasting models---constant-velocity dead reckoning; recurrent, convolutional and Transformer encoders; and variants consuming the environmental descriptors and signed-distance fields---under one fixed protocol (AdamW~\cite{loshchilov2019adamw}, cosine schedule, batch size 256, Huber loss~\cite{huber1964robust}, multiple seeds), on every \tracka\ leaf and under combined-source and leave-one-source-out pools; \trackb\ was exercised the same way and supports $\mathrm{minADE@}K$/$\mathrm{minFDE@}K$. All configurations trained without loading, alignment or schema errors. The purpose of these runs is only to establish usability; a benchmark analysis of forecasting methods is beyond the scope of a Data Descriptor, and the numbers below should not be read as one. The unoptimised reference errors were roughly 90--200~m of mean displacement error for 10-min-ahead forecasting, smaller in open Danish and United States waters, larger in the constrained-port Piraeus scenes. These figures are starting points rather than performance limits: no hyperparameter search, architecture search or ensembling was applied. For physical context, the median reported length of \tracka\ cargo and tanker vessels carrying a length field is 160~m (IQR 103--200~m), so an error near 100~m after ten minutes is under one ship length for the classes that dominate the release. The per-model, per-seed and per-scene outputs, training and evaluation code, and pretrained weights (\texttt{checkpoints/}) are released to support protocol reuse.

\FloatBarrier

\section*{Usage Notes}

\paragraph{Loading and recommended view.}
\tracka\ and \trackb\ share one row schema and differ only in array length (30 versus 90/180 points). Environment tensors align to the CSV rows through \path{sample_ids.npy}, and the masks load with \texttt{np.load(path)["masks"]}. The recommended evaluation set is a one-line filter on the inline flag, \texttt{df[df["osm\_temporal\_consistent"] == "true"]}; keeping the inconsistent rows suits studies of port and dock-side infrastructure, for which the United States \trackb\ cohort is most relevant. Environment-aware models using the Piraeus subset should pick the context tree (\path{context_v1/} or \path{context_v1_2019osm/}) matching their temporal assumption.

\paragraph{Task ladder.}
Trajectory-only \tracka\ forecasting is the simplest entry task: predict the 30-step future local trajectory from the 30-step history. Environment-aware forecasting adds one or more of the raster, SDF, vector or scalar records; interaction-aware forecasting adds social-neighbour records; and joint-context forecasting uses both. \trackb\ should be used for long-horizon or multimodal forecasting, with $\mathrm{minADE@}K$ / $\mathrm{minFDE@}K$ reported for models that emit multiple futures.

\subsection*{Method compatibility}

The fixed 20-s grid, the two horizon pairs, the overlapping windows and the target-centric 3-km social neighbourhood suit some methods better than others. Fixed-length tensor consumers fit directly: recurrent, temporal-convolutional, Transformer, graph and diffusion sequence models, their context-conditioned variants, and multimodal predictors evaluated with $\mathrm{minADE@}K$/$\mathrm{minFDE@}K$ on \trackb. Kalman, IMM and other physics-based estimators run on the windows but gain nothing from the grid; kernel and Gaussian-process methods may prefer the native irregular timestamps, which the per-point flags in the released segments recover. Methods needing genuinely irregular sampling, horizons beyond 60 minutes, non-overlapping windows by construction, or a scene-level interaction graph should not use the windows as released but can build what they need from the released segments in a few lines, without re-running the pipeline; the full Stage-02--15 configuration is a single YAML file, so variant releases are a configuration edit.

\subsection*{Evaluation caveats}

Aggregate metrics can hide scene dependence: environmental context is most informative in nearshore, constrained and harbour scenes, and social context is sparse in open water, so scene and neighbour-density stratification is recommended whenever a method uses context features. Interpolated stretches favour constant-velocity extrapolation, so the per-window interpolation ratios should be reported and stratified on when comparing methods across sources.

\paragraph{Cross-cohort confounds.}
The four cohorts differ along several axes at once (Table~\ref{tab:confounds}): publisher, calendar period and season, spatial extent, fleet mix, native reporting density and interpolated share, interaction density, and contextual-data availability. Leave-one-region-out evaluation on this dataset therefore measures transfer across a joint source--region--time domain, not geographic generalisation alone; a drop on a held-out cohort may reflect seasonal or temporal shift, reporting density or fleet mix as much as geography, and the released per-sample covariates (month, interpolation ratios, ship class, neighbour count, scene tier) let a user test which. Users who want to isolate geography as far as this release permits should restrict leave-one-region-out to the three 2025 feeds and report the Greek cohort separately, noting that a March-versus-August/September seasonal contrast remains; combined-source and leave-one-source-out protocols should both be reported, since they fail in different ways.

\begin{table}[!htb]
\centering
\caption{\textbf{Cross-cohort confounds.} Native interval is the median inter-report spacing before resampling; grid-interpolated share is the mean fraction of \tracka\ window points falling between two native reports (a property of the 20-s grid rather than a defect); neighbour density is the share of \tracka\ samples with at least one vessel within 3 km. Effective test-cell sizes are from the vessel-level bootstrap of the sampling-frame subsection.}
\label{tab:confounds}
\footnotesize
\setlength{\tabcolsep}{4pt}
\begin{tabularx}{\linewidth}{@{}l Y Y Y Y@{}}
\toprule
 & Denmark & United States & Greece & Norway \\
\midrule
Publisher; period & DMA; Sep 2025 & NOAA; Mar 2025 & Zenodo release; 2019 & Kystdatahuset; Aug--Sep 2025 \\
Spatial extent & regional sea & continental coasts & single port basin & Skagerrak / Oslofjord \\
Dominant fleet & cargo & mixed, ocean transit & tanker and ferry & heterogeneous, large unknown share \\
Native interval; grid-interp.\ share & 10 s; 0.89 & 89 s; 0.97 & 11 s; 0.92 & 8 s; 0.83 \\
Neighbour density; wave fields & 20.6\%; yes & 6.8\%; partial & 24.1\%; none (pre-2022) & 1.9\%; yes \\
Effective test size (A / B) & 1,240 / 250 & 1,030 / 180 & 300 / 62 & 190 / 27 \\
\bottomrule
\end{tabularx}
\end{table}

\paragraph{Dependence and small cohorts.}
Windows sharing a vessel or segment are not independent, and the sampling-frame subsection measures the cost: effective test-cell sizes are one to two orders of magnitude below nominal counts. Uncertainty should therefore come from a cluster bootstrap resampled at the MMSI level, with grouped cross-validation at the vessel or segment level; both are one-line operations given the window-to-segment mapping, and the implementation is released. For any cell with fewer than 500 test windows --- including the Greek and Norwegian \trackb\ cohorts --- report the median with a BCa bootstrap interval from at least 2{,}000 vessel-level resamples instead of a mean~\cite{efron1986bootstrap}: error distributions are heavy-tailed (mean-to-median ratios of 1.1--2.8, the top 1\% of errors contributing 3--19\% of the total), and a mean over 132 windows from 22 vessels is not stable. At least three random seeds are recommended for trained models, five for summary tables.

\paragraph{Longer horizons.}
A 60-min-history, 180-min-future track requires at least 240 minutes of continuous cleaned record, which 4.6\%, 6.0\% and 5.1\% of Danish, United States and Norwegian segments provide but only 0.2\% of Greek segments. Such a configuration is planned for a future version and would cover three of the four regions at usable size; users needing it sooner can window it from the released segments directly.

\subsection*{Limitations}

The dataset inherits the limitations of AIS: uneven receiver coverage, variable reporting frequency, delayed or duplicated messages, and missing or inconsistent static metadata; the pipeline reduces but does not eliminate these. The 20-s grid and the two horizon pairs are design commitments of this benchmark rather than properties of AIS, trading generality for cross-region comparability; users needing irregular sampling, longer horizons, non-overlapping windows or scene-level graphs should build from the released segments rather than the windows. Released windows are not independent observations: they overlap heavily, vessel contributions are uneven, and effective test-cell sizes are one to two orders of magnitude below nominal counts (Table~\ref{tab:sampling}), so inference must use vessel-level resampling. The social context is target-centric and limited to ten neighbours within 3~km; the cap is almost never reached (${\leq}0.07\%$ of samples), so the binding limits are the radius and the target-centric framing, which support interaction-aware forecasting of one designated vessel but not joint multi-agent prediction over a scene; a scene-level graph can be rebuilt from the released segments, though it will include vessels that are egos of other splits. The environmental context comes primarily from OSM; bathymetry, tides, currents, traffic regulations and port schedules are absent, wave and swell fields are missing for the whole 2019 Greek cohort and for 6.8\% of United States \tracka\ and 36.1\% of \trackb\ samples, and empty cells are never imputed. The Stage-17 deployment argument assumes a map about as complete as OSM in the release regions, which sparsely mapped waters may not satisfy. The United States \trackb\ cohort retains a 16\% temporally-inconsistent fraction that includes dock-side berthing; two Danish and two Norwegian open-sea tiles still fail the Overpass refill, where no coastline features are expected; and the class labels of 35.5\% of Norwegian \tracka\ and 29.9\% of \trackb\ windows come from the external lookup described in Methods, with about 30\% of that cohort still unclassified.

\subsection*{Ethical and dual-use considerations}

AIS is broadcast for maritime safety under SOLAS Chapter~V, and the released tables contain vessel-movement records rather than human-subject variables. Nevertheless, MMSI-based vessel identifiers can sometimes be linked to external vessel registries, and aggregating AIS into a machine-learning benchmark can create dual-use risks. \datasetname\ is intended for scientific research, reproducible benchmarking and model development. Released identifiers should be treated as research keys and should not be used to re-identify vessels or to support non-research surveillance and operational monitoring beyond the scope of the released benchmark. Users should follow the licences and attribution requirements of the original AIS providers and of OpenStreetMap-derived context~\cite{openstreetmap}.

\section*{Code Availability}

Construction scripts, dataset loaders, baseline training and evaluation code,
plotting scripts and configuration files are available at \codeurl, covering AIS
preprocessing, window construction, context generation, Stage-17 checking, loading,
evaluation and figure generation. 

\section*{Declaration of generative AI use}

During the preparation of this work, the authors used Anthropic Claude to assist with code implementation and refactoring, documentation, LaTeX formatting, and language editing. The authors made all methodological and analytical decisions and reviewed and validated all AI-assisted outputs. Claude was not used to generate, alter, synthesize, or impute AIS or contextual source records, or to calculate the numerical results reported in the manuscript. The authors take full responsibility for the manuscript, code and dataset.

\section*{Funding}

This work was supported by the Key Research and Development Program of Shandong Province (Grant No.~2022CXGC020403), the Major Strategic Product Innovation (Class A) Project (Grant No.~BA2023008), and the National Science and Technology Major Project of China (Grant No.~2026ZD1611800).

\section*{Acknowledgements}

We thank the Danish Maritime Authority, NOAA MarineCadastre, the authors of the Piraeus AIS open release~\cite{tritsarolis2022piraeus} and the Norwegian Coastal Administration (Kystverket) for making maritime data publicly available. Map data are copyright OpenStreetMap contributors under the Open Database License~\cite{openstreetmap}, and the historical OSM extracts are courtesy of Geofabrik~\cite{geofabrik}. Weather and sea-state fields are derived from ERA5 and ECMWF WAM via Open-Meteo~\cite{openmeteo,hersbach2020era5}. Coastlines in Fig.~\ref{fig:geographic} are drawn from the public-domain Natural Earth 10\,m vectors. The data-card structure follows the datasheet template of Gebru et al.~\cite{gebru2021datasheets}.

\section*{Author contributions}

K.M. conceived the study, designed and constructed the dataset, developed the data-processing and validation pipelines, curated and released the data and code, performed the analyses, prepared the figures, and wrote the manuscript. Q.H. provided supervision and guidance on the study design and technical validation. X.H. provided domain guidance and revised the manuscript. J.Y. supervised the project and revised the manuscript. C.S. assisted with AIS preprocessing and data validation. T.G. assisted with data cleaning and quality checks. C.N. and Z.Z. assisted with contextual-data validation and documentation. H.W. assisted with data curation and visualisation. J.S. assisted with dataset inspection and documentation. C.W. provided guidance on software engineering and reproducibility and revised the manuscript. All authors reviewed and approved the manuscript.

\section*{Competing interests}

The authors declare no competing interests.

\bibliographystyle{unsrt}
\bibliography{refs}

\begin{thebibliography}{10}

\bibitem{perera2012maritime}
Lokukaluge~Prasad Perera, Paulo Oliveira, and Carlos Guedes~Soares.
\newblock Maritime traffic monitoring based on vessel detection, tracking, state estimation, and trajectory prediction.
\newblock {\em IEEE Transactions on Intelligent Transportation Systems}, 13(3):1188--1200, 2012.

\bibitem{zhang2022beyond}
Xiaocai Zhang, Xiuju Fu, Zhe Xiao, Haiyan Xu, and Zheng Qin.
\newblock Vessel trajectory prediction in maritime transportation: Current approaches and beyond.
\newblock {\em IEEE Transactions on Intelligent Transportation Systems}, 23(11):19980--19998, 2022.

\bibitem{tu2017aissurvey}
Enmei Tu, Guanghao Zhang, Lily Rachmawati, Eshan Rajabally, and Guang-Bin Huang.
\newblock Exploiting {AIS} data for intelligent maritime navigation: A comprehensive survey from data to methodology.
\newblock {\em IEEE Transactions on Intelligent Transportation Systems}, 19(5):1559--1582, 2018.

\bibitem{yang2019bigdata}
Dong Yang, Lingxiao Wu, Shuaian Wang, Haiying Jia, and Kevin~X. Li.
\newblock How big data enriches maritime research -- a critical review of automatic identification system (ais) data applications.
\newblock {\em Transport Reviews}, 39(6):755--773, 2019.

\bibitem{liang2022finegrained}
Maohan Liang, Ryan~Wen Liu, Yang Zhan, Huanhuan Li, Fenghua Zhu, and Fei-Yue Wang.
\newblock Fine-grained vessel traffic flow prediction with a spatio-temporal multigraph convolutional network.
\newblock {\em IEEE Transactions on Intelligent Transportation Systems}, 23(12):23694--23707, 2022.

\bibitem{murray2021regional}
Brian Murray and Lokukaluge~P. Perera.
\newblock An {AIS}-based deep learning framework for regional ship behavior prediction.
\newblock {\em Reliability Engineering \& System Safety}, 215:107819, 2021.

\bibitem{pallotta2013tread}
Giuliana Pallotta, Michele Vespe, and Karna Bryan.
\newblock Vessel pattern knowledge discovery from ais data: A framework for anomaly detection and route prediction.
\newblock {\em Entropy}, 15(6):2218--2245, 2013.

\bibitem{nguyen2022geotracknet}
Duong Nguyen, Rodolphe Vadaine, Guillaume Hajduch, Ren{\'e} Garello, and Ronan Fablet.
\newblock {GeoTrackNet}---a maritime anomaly detector using probabilistic neural network representation of {AIS} tracks and a contrario detection.
\newblock {\em IEEE Transactions on Intelligent Transportation Systems}, 23(6):5655--5667, 2022.

\bibitem{ribeiro2023anomaly}
Claudio~V. Ribeiro, Aline Paes, and Daniel de~Oliveira.
\newblock Ais-based maritime anomaly traffic detection: A review.
\newblock {\em Expert Systems with Applications}, 231:120561, 2023.

\bibitem{wolsing2022anomaly}
Konrad Wolsing, Linus Roepert, Jan Bauer, and Klaus Wehrle.
\newblock Anomaly detection in maritime ais tracks: A review of recent approaches.
\newblock {\em Journal of Marine Science and Engineering}, 10(1):112, 2022.

\bibitem{huang2024classification}
I-Lun Huang, Man-Chun Lee, Chung-Yuan Nieh, and Juan-Chen Huang.
\newblock Ship classification based on ais data and machine learning methods.
\newblock {\em Electronics}, 13(1):98, 2024.

\bibitem{han2025fishing}
Fangcheng Han, Yang Liu, Hao Tian, Jianchao Li, and Yongjun Tian.
\newblock A comprehensive framework incorporating deep learning for analyzing fishing vessel activity using automatic identification system data.
\newblock {\em ICES Journal of Marine Science}, 82(2):fsae166, 2025.

\bibitem{park2021eta}
Kikun Park, Sunghyun Sim, and Hyerim Bae.
\newblock Vessel estimated time of arrival prediction system based on a path-finding algorithm.
\newblock {\em Maritime Transport Research}, 2:100012, 2021.

\bibitem{zhang2020destination}
Chengkai Zhang, Junchi Bin, Wells Wang, Xiang Peng, Rui Wang, Richard Halldearn, and Zheng Liu.
\newblock Ais data driven general vessel destination prediction: A random forest based approach.
\newblock {\em Transportation Research Part C: Emerging Technologies}, 118:102729, 2020.

\bibitem{gao2024graph}
Miao Gao, Maohan Liang, Anmin Zhang, Yingjun Hu, and Jixiang Zhu.
\newblock Multi-ship encounter situation graph structure learning for ship collision avoidance based on ais big data with spatio-temporal edge and node attention graph convolutional networks.
\newblock {\em Ocean Engineering}, 301:117605, 2024.

\bibitem{chen2020reconstruction}
X.~Chen, J.~Ling, Y.~Yang, H.~Zheng, P.~Xiong, O.~Postolache, and Y.~Xiong.
\newblock Ship trajectory reconstruction from ais sensory data via data quality control and prediction.
\newblock {\em Mathematical Problems in Engineering}, 2020:7191296, 2020.

\bibitem{zhang2018reconstruction}
Liye Zhang, Qiang Meng, Zhe Xiao, and Xiuju Fu.
\newblock A novel ship trajectory reconstruction approach using ais data.
\newblock {\em Ocean Engineering}, 159:165--174, 2018.

\bibitem{zhang2022denoising}
J.~Zhang, X.~Ren, H.~Li, and Z.~Yang.
\newblock Incorporation of deep kernel convolution into density clustering for shipping ais data denoising and reconstruction.
\newblock {\em Journal of Marine Science and Engineering}, 10(9):1319, 2022.

\bibitem{capobianco2021deep}
Samuele Capobianco, Nicola Forti, Leonardo~M Millefiori, Paolo Braca, and Peter Willett.
\newblock Deep learning methods for vessel trajectory prediction based on recurrent neural networks.
\newblock {\em IEEE Transactions on Aerospace and Electronic Systems}, 57(6):4329--4346, 2021.

\bibitem{tang2022lstm}
Huang Tang, Yong Yin, and Helong Shen.
\newblock A model for vessel trajectory prediction based on long short-term memory neural network.
\newblock {\em Journal of Marine Engineering \& Technology}, 21(3):136--145, 2022.

\bibitem{you2020stseq2seq}
Lan You, Siyu Xiao, Qingxi Peng, Christophe Claramunt, Xuewei Han, Zhengyi Guan, and Jiahe Zhang.
\newblock {ST-Seq2Seq}: A spatio-temporal feature-optimized {Seq2Seq} model for short-term vessel trajectory prediction.
\newblock {\em IEEE Access}, 8:218565--218574, 2020.

\bibitem{liu2022deeplearning}
Ryan~Wen Liu, Maohan Liang, Jiangtian Nie, Wei Yang~Bryan Lim, Yang Zhang, and Mohsen Guizani.
\newblock Deep learning-powered vessel trajectory prediction for improving smart traffic services in maritime internet of things.
\newblock {\em IEEE Transactions on Network Science and Engineering}, 9(5):3080--3094, 2022.

\bibitem{nguyen2021traisformer}
Duong Nguyen, Alexis Le~Guilcher, Marie Chambon, and Ronan Fablet.
\newblock {TrAISformer}---a transformer network with sparse augmented data representation for {AIS} trajectory prediction.
\newblock {\em arXiv preprint arXiv:2109.03958}, 2021.

\bibitem{qiang2023mstformer}
Huimin Qiang, Zhiyuan Guo, Shiyuan Xie, and Xiaodong Peng.
\newblock Mstformer: Motion inspired spatial-temporal transformer with dynamic-aware attention for long-term vessel trajectory prediction.
\newblock {\em arXiv preprint arXiv:2303.11540}, 2023.

\bibitem{li2023review}
Huanhuan Li, Hang Jiao, and Zaili Yang.
\newblock Ship trajectory prediction based on machine learning and deep learning: A systematic review and methods analysis.
\newblock {\em Engineering Applications of Artificial Intelligence}, 126:107062, 2023.

\bibitem{alahi2016social}
Alexandre Alahi, Kratarth Goel, Vignesh Ramanathan, Alexandre Robicquet, Li~Fei-Fei, and Silvio Savarese.
\newblock Social {LSTM}: Human trajectory prediction in crowded spaces.
\newblock In {\em Proc. IEEE CVPR}, pages 961--971, 2016.

\bibitem{gupta2018social}
Agrim Gupta, Justin Johnson, Li~Fei-Fei, Silvio Savarese, and Alexandre Alahi.
\newblock Social {GAN}: Socially acceptable trajectories with generative adversarial networks.
\newblock In {\em Proc. IEEE CVPR}, pages 2255--2264, 2018.

\bibitem{salzmann2020trajectron++}
Tim Salzmann, Boris Ivanovic, Punarjay Chakravarty, and Marco Pavone.
\newblock {Trajectron++}: Dynamically-feasible trajectory forecasting with heterogeneous data.
\newblock In {\em Computer Vision--ECCV 2020}, volume 12363 of {\em Lecture Notes in Computer Science}, pages 683--700, 2020.

\bibitem{mohamed2020socialstgcnn}
Abduallah Mohamed, Kun Qian, Mohamed Elhoseiny, and Christian Claudel.
\newblock Social-stgcnn: A social spatio-temporal graph convolutional neural network for human trajectory prediction.
\newblock In {\em Proc. IEEE/CVF Conference on Computer Vision and Pattern Recognition (CVPR)}, pages 14424--14432, 2020.

\bibitem{yuan2021agentformer}
Ye~Yuan, Xinshuo Weng, Yanglan Ou, and Kris~M. Kitani.
\newblock Agentformer: Agent-aware transformers for socio-temporal multi-agent forecasting.
\newblock In {\em Proc. IEEE/CVF International Conference on Computer Vision (ICCV)}, pages 9813--9823, 2021.

\bibitem{zhou2022hivt}
Zikang Zhou, Luyao Ye, Jianping Wang, Kui Wu, and Kejie Lu.
\newblock Hivt: Hierarchical vector transformer for multi-agent motion prediction.
\newblock In {\em Proc. IEEE/CVF Conference on Computer Vision and Pattern Recognition (CVPR)}, pages 8823--8833, 2022.

\bibitem{ngiam2022scene}
Jiquan Ngiam, Benjamin Caine, Vijay Vasudevan, Zhengdong Zhang, Hao-Tien~Lewis Chiang, Jeffrey Ling, Rebecca Roelofs, Alex Bewley, Chenxi Liu, Ashish Venugopal, David Weiss, Ben Sapp, Zhifeng Chen, and Jonathon Shlens.
\newblock Scene transformer: A unified architecture for predicting multiple agent trajectories.
\newblock In {\em International Conference on Learning Representations}, 2022.

\bibitem{shi2022mtr}
Shaoshuai Shi, Li~Jiang, Dengxin Dai, and Bernt Schiele.
\newblock Motion transformer with global intention localization and local movement refinement.
\newblock In {\em Advances in Neural Information Processing Systems}, volume~35, pages 6531--6543, 2022.

\bibitem{ma2025diffusion}
Kun Ma, Qilong Han, and Jingzheng Yao.
\newblock Multi-ship future interaction trajectory prediction via pre-initializer diffusion model.
\newblock In {\em Proceedings of the 24th International Conference on Autonomous Agents and Multiagent Systems}, pages 1408--1417, 2025.

\bibitem{ma2025dda}
Kun Ma, Qilong Han, Jingzheng Yao, Changmao Wu, and Yuntao Zhang.
\newblock {DDA}: Distillation-driven acceleration of the reverse diffusion process for stochastic multi-ship trajectory prediction.
\newblock In {\em Proc. IEEE International Conference on Acoustics, Speech and Signal Processing (ICASSP)}, pages 1--5, 2025.

\bibitem{tritsarolis2022piraeus}
Andreas Tritsarolis, Yannis Kontoulis, and Yannis Theodoridis.
\newblock The piraeus {AIS} dataset for large-scale maritime data analytics.
\newblock {\em Data in Brief}, 40:107782, 2022.
\newblock Associated data record: Zenodo, doi:10.5281/zenodo.6323416.

\bibitem{vespe2018brest}
Kostas Patroumpas, Dimitris Spirelis, Eirini Chondrodima, Haris Georgiou, Petros Petrou, Panayiotis Tampakis, Spyros Sideridis, Nikos Pelekis, and Yannis Theodoridis.
\newblock Final dataset of trajectory synopses over {AIS} kinematic messages in {Brest} area (ver. 0.8), 2018.

\bibitem{figshare2019ushant}
Pierre Gloaguen, Laetitia Chapel, Chlo{\'e} Friguet, Guillaume Hajduch, and Rodolphe Vadaine.
\newblock {Ushant AIS} dataset, 2019.

\bibitem{ray2019hermes}
Cyril Ray, Richard Dr{\'e}o, Elena Camossi, Anne-Laure Jousselme, and Cl{\'e}ment Iphar.
\newblock Heterogeneous integrated dataset for maritime intelligence, surveillance, and reconnaissance.
\newblock {\em Data in Brief}, 25:104141, 2019.

\bibitem{dtu2023ais}
Kristoffer~Vinther Olesen and Line Katrine~Harder Clemmensen.
\newblock {AIS} trajectories from danish waters for abnormal behavior detection, 2023.

\bibitem{caesar2020nuscenes}
Holger Caesar, Varun Bankiti, Alex~H Lang, Sourabh Vora, Venice~Erin Liong, Qiang Xu, Anush Krishnan, Yu~Pan, Giancarlo Baldan, and Oscar Beijbom.
\newblock {nuScenes}: A multimodal dataset for autonomous driving.
\newblock In {\em Proc. IEEE CVPR}, pages 11621--11631, 2020.

\bibitem{chang2019argoverse}
Ming-Fang Chang, John Lambert, Patsorn Sangkloy, Jagjeet Singh, Slawomir Bak, Andrew Hartnett, De~Wang, Peter Carr, Simon Lucey, Deva Ramanan, and James Hays.
\newblock Argoverse: 3d tracking and forecasting with rich maps.
\newblock In {\em Proceedings of the IEEE/CVF Conference on Computer Vision and Pattern Recognition}, pages 8748--8757, 2019.

\bibitem{ettinger2021large}
Scott Ettinger, Shuyang Cheng, Benjamin Caine, Chenxi Liu, Hang Zhao, Sabeek Pradhan, Yuning Chai, Ben Sapp, Charles~R. Qi, Yin Zhou, Zoey Yang, Aur{\'e}lien Chouard, Pei Sun, Jiquan Ngiam, Vijay Vasudevan, Alexander McCauley, Jonathon Shlens, and Dragomir Anguelov.
\newblock Large scale interactive motion forecasting for autonomous driving: The {Waymo} open motion dataset.
\newblock In {\em Proceedings of the IEEE/CVF International Conference on Computer Vision}, pages 9710--9719, 2021.

\bibitem{dma2016ais}
{Danish Maritime Authority}.
\newblock Historical {AIS} data.
\newblock Danish Maritime Authority data archive, 2025.
\newblock September 2025 daily archives; accessed October 2025.

\bibitem{noaaais}
{National Oceanic and Atmospheric Administration} and {Bureau of Ocean Energy Management}.
\newblock {MarineCadastre.gov AIS} vessel traffic data.
\newblock MarineCadastre.gov, 2025.
\newblock March 2025 daily files; accessed October 2025.

\bibitem{kystverket}
{Norwegian Coastal Administration}.
\newblock {AIS} open data via {Kystdatahuset}.
\newblock Kystdatahuset, 2025.
\newblock August--September 2025 extracts; accessed May 2026.

\bibitem{openmeteo}
Patrick Zippenfenig.
\newblock Open-meteo.com weather {API}.
\newblock Computer software, Zenodo, 2023.

\bibitem{hersbach2020era5}
Hans Hersbach, Bill Bell, Paul Berrisford, Shoji Hirahara, Andr{\'a}s Hor{\'a}nyi, Joaqu{\'i}n Mu{\~n}oz-Sabater, Julien Nicolas, Carole Peubey, Raluca Radu, Dinand Schepers, Adrian Simmons, Cornel Soci, Saleh Abdalla, Xavier Abellan, Gianpaolo Balsamo, Peter Bechtold, Gionata Biavati, Jean Bidlot, Massimo Bonavita, Giovanna De~Chiara, Per Dahlgren, Dick Dee, Michail Diamantakis, Rossana Dragani, Johannes Flemming, Richard Forbes, Manuel Fuentes, Alan Geer, Leo Haimberger, Sean Healy, Robin~J. Hogan, El{\'i}as H{\'o}lm, Marta Janiskov{\'a}, Sarah Keeley, Patrick Laloyaux, Philippe Lopez, Cristina Lupu, Gabor Radnoti, Patricia de~Rosnay, Iryna Rozum, Freja Vamborg, Sebastien Villaume, and Jean-No{\"e}l Th{\'e}paut.
\newblock The {ERA5} global reanalysis.
\newblock {\em Quarterly Journal of the Royal Meteorological Society}, 146(730):1999--2049, 2020.

\bibitem{geofabrik}
{Geofabrik GmbH}.
\newblock {OpenStreetMap} data extracts and historical archive.
\newblock Geofabrik download server, \url{https://download.geofabrik.de/}, 2020.
\newblock Historical Greece snapshot file greece-200101.osm.pbf.

\bibitem{ma2026maris_data}
Kun Ma, Qilong Han, Xiao Han, Jingzheng Yao, Chengjing Song, Tianyu Gao, Chunrui Na, Ziqi Zhou, Hao Wang, Jiaying Sun, and Changmao Wu.
\newblock {MARIS-Forecast}: a multi-region {AIS} trajectory dataset with temporally aligned maritime context for vessel trajectory forecasting.
\newblock Zenodo, 2026.
\newblock \url{https://doi.org/10.5281/zenodo.22133156}.

\bibitem{openstreetmap}
{OpenStreetMap contributors}.
\newblock {OpenStreetMap} planet dump.
\newblock OpenStreetMap Foundation, \url{https://planet.openstreetmap.org/}, 2026.
\newblock Open Database License.

\bibitem{loshchilov2019adamw}
Ilya Loshchilov and Frank Hutter.
\newblock Decoupled weight decay regularization.
\newblock In {\em Proc. International Conference on Learning Representations (ICLR)}, 2019.

\bibitem{huber1964robust}
Peter~J. Huber.
\newblock Robust estimation of a location parameter.
\newblock {\em Annals of Mathematical Statistics}, 35(1):73--101, 1964.

\bibitem{efron1986bootstrap}
Bradley Efron and Robert Tibshirani.
\newblock Bootstrap methods for standard errors, confidence intervals, and other measures of statistical accuracy.
\newblock {\em Statistical Science}, 1(1):54--75, 1986.

\bibitem{gebru2021datasheets}
Timnit Gebru, Jamie Morgenstern, Briana Vecchione, Jennifer~Wortman Vaughan, Hanna Wallach, Hal Daum{\'e}~III, and Kate Crawford.
\newblock Datasheets for datasets.
\newblock {\em Communications of the ACM}, 64(12):86--92, 2021.

\end{thebibliography}

\end{document}